\documentclass[a4paper,fleqn]{cas-sc}

\usepackage[authoryear]{natbib}
\usepackage{amsmath}
\usepackage{float}

\usepackage{tabularx}
\usepackage{soul,color}
\usepackage{pdflscape}
\usepackage{rotating}
\usepackage{makecell}
\usepackage{placeins}
\usepackage{booktabs}
\usepackage{caption}
\usepackage{graphicx}
\usepackage{amsthm}

\newtheorem{definition}{Definition}[section]
\usepackage{enumitem}

\usepackage{algorithm}
\usepackage{algpseudocode}
\usepackage{multirow}
\usepackage{siunitx}
\usepackage{amssymb}
\usepackage{tikz}
\usetikzlibrary{positioning,arrows.meta,shapes.geometric,fit,backgrounds,calc}

\allowdisplaybreaks

\usepackage[normalem]{ulem}   

\usepackage{hyperref}
\usepackage{subcaption}
\usepackage[english]{babel}
\usepackage{etoolbox}
\usepackage{xspace}

\usepackage[pagewise]{lineno}

\def\tsc#1{\csdef{#1}{\textsc{\lowercase{#1}}\xspace}}
\tsc{ABM}
\tsc{LLM}
\tsc{OD}
\tsc{KTDB}

\usepackage{xcolor}
\definecolor{inpblue}{HTML}{D7E3FC}
\definecolor{inpblueln}{HTML}{4C78A8}
\definecolor{reasongreen}{HTML}{D8EFDC}
\definecolor{reasongreenln}{HTML}{2E8B57}
\definecolor{actionred}{HTML}{FBDAD7}
\definecolor{actionredln}{HTML}{C0392B}
\definecolor{neutgray}{HTML}{ECECEC}
\newcommand{\exbox}[4]{%
  \fcolorbox{#1}{#2}{\begin{minipage}{\dimexpr\linewidth-2\fboxsep-2\fboxrule}%
  \textbf{\footnotesize #3}\\[2pt]\footnotesize #4\end{minipage}}}

\graphicspath{{figures/}{output/figures/}}

\newcommand{\pmsd}[1]{\,\ensuremath{{\scriptstyle\pm#1}}}

\providecommand{\captionof}[2]{\def\@captype{#1}\caption{#2}}
\makeatletter\ExplSyntaxOn
\NewDocumentCommand \casboxcaption { }
  { \__reset_fig: \dim_set:Nn \l_fig_width_dim { \linewidth } \cs_set_eq:NN \@makecaption \__make_fig_caption:nn }
\ExplSyntaxOff\makeatother

\begin{document}
\let\WriteBookmarks\relax
\setcounter{topnumber}{3}
\setcounter{bottomnumber}{2}
\setcounter{totalnumber}{5}
\renewcommand{\topfraction}{0.9}
\renewcommand{\bottomfraction}{0.8}
\renewcommand{\textfraction}{0.07}
\renewcommand{\floatpagefraction}{0.75}

\shorttitle{PaRD-Act: Persona-as-Rationale Distillation for Activity-Chain Generation}
\shortauthors{G. Feng, C. Yoon, S. Woo, and S. Choi}

\title[mode=title]{PaRD-Act: Persona-as-Rationale Distillation for Activity-Chain Generation}

\author[1]{Guoliang Feng}[orcid=0000-0003-0287-250X]
\ead{feng0504@umn.edu}
\credit{Conceptualization, Methodology, Software, Formal analysis, Visualization, Investigation, Writing - original draft, Writing - review \& editing}

\author[2]{Chaewon Yoon}
\ead{ashleycwyoon@konkuk.ac.kr}
\credit{Data curation, Investigation}

\author[2]{Soomin Woo}
\ead{soominwoo@konkuk.ac.kr}
\credit{Methodology, Validation, Data curation, Funding acquisition, Writing - review \& editing}

\author[1]{Seongjin Choi}[orcid=0000-0001-7140-537X]
\cormark[1]
\ead{chois@umn.edu}
\credit{Conceptualization, Methodology, Software, Supervision, Writing - review \& editing}

\address[1]{Department of Civil, Environmental, and Geo-Engineering, University of Minnesota, Minneapolis, MN 55455, USA}
\address[2]{Department of Civil and Environmental Engineering, Konkuk University, Seoul 10587, Republic of Korea}

\cortext[1]{Corresponding author}

\begin{abstract}
Activity chains describe the sequence of individuals' daily activities and trips, including activity types, locations, durations, and transportation modes. They provide essential information for travel behavior analysis and transportation planning. Existing methods commonly use demographic attributes to generate activity chains beyond the limited samples of household travel surveys (HTS), but generally lack editable personas that explicitly represent the behavioral context associated with activity chains. This study proposes persona-as-rationale distillation for activity-chain generation (PaRD-Act), a teacher-student framework that transfers survey-based behavioral representations to a compact activity-chain generator. The teacher uses abductive inference to construct plausible personas and behavioral rationales from respondents' information on demographics and observed activity chains. The compact open-weight student then learns the reverse generative relationship through conditional maximum-likelihood training on these explanations and observed activity chains, so that it can generate these components sequentially from demographic attributes alone. The framework further calibrates the individual outputs to agree with the population-level distribution of observed activity. The proposed framework is evaluated against six activity-chain generation baselines using four HTS from Minneapolis-Saint Paul in the US, England in the UK, the Netherlands, and Melbourne, Australia. PaRD-Act outperforms all baseline methods across four regions under the same candidate selection and school-activity repair, with realism scores 7-13\% lower than those of the strongest aligned baseline. Further experiments show that rationales improve activity-chain structure, and persona interventions produce changes in generated activity chains consistent with edits to behavioral context. The interactive demo is publicly available at \url{https://umn-choi-lab.github.io/activity-chains/}.
\end{abstract}

\begin{highlights}
\item A teacher LLM infers personas and rationales from observed activity chains
\item A compact student generates persona, rationale, and chain from demographics
\item Rationales reduce short-chain bias and improve activity start-time fidelity
\item Editing personas steers car use, escorting, socializing, and work in chains
\item Outperforms six baselines in realism across four regional travel surveys
\end{highlights}

\begin{keywords}
Activity-chain generation 
\sep Travel behavior 
\sep Generative AI
\sep Large language models
\sep Knowledge distillation 
\end{keywords}

\maketitle

\section{Introduction}\label{sec:intro}


Daily activity chains describe the sequence of individual activities and associated travel throughout the day, providing essential information to understand  individual travel behavior \citep{pinjari2011activity} and support transportation and urban planning \citep{castiglione2015primer}. Household travel surveys (HTS) are one of the major sources of activity-chain data, but these surveys cover only a limited sample in population and time. Generation methods have been proposed to generate activity chains beyond the HTS observations, and existing activity-chain generation methods include activity-based models (ABMs), statistical models, and deep generative models.  ABMs generate daily schedules through choice models for activity participation, tour frequency, timing, and stops, which use the behavioral constraints and relationships estimated from HTS \citep{bhat1999activity,bradley2010sacsim,activitysim2025platform}. Statistical models use Markov chains or Bayesian networks to model activity sequences and transitions based on HTS \citep{wang2024tvmc,joubert2020bayesian}. Deep generative models learn the joint distribution of demographic attributes and activity chains from survey data to generate full-day schedules \citep{liao2024deepactivity,deepcam2025}. Despite their methodological differences, these approaches commonly use structured demographic and socioeconomic attributes to condition activity-chain generation.

However, these structured attributes alone cannot fully explain differences in daily activity patterns. Individuals with similar characteristics may exhibit different daily activity patterns due to differences in routines, preferences, and obligations \citep{hanson1988systematic,pas1987intrapersonal,pas1988weekly,axhausen2002rhythms,schlich2003habitual,susilo2014repetitions}. For example, evidence from the English National Travel Survey shows that telework affects weekly travel patterns among otherwise similar individuals \citep{caldarola2022teleworkers}. Moreover, real-life individuals have a rich variety in mobility behavior coming from different motivations and needs, such as distinct travel patterns for caregiving responsibilities and remote-work arrangements. 
The existing generators reproduce only the observed activity-chain distributions based on demographics attributes without an explicit and editable persona representing the context of behavior that induces such movement patterns. 


\begin{figure}[pos=t, width=0.99\textwidth]
\centering
\includegraphics[width=0.99\linewidth]{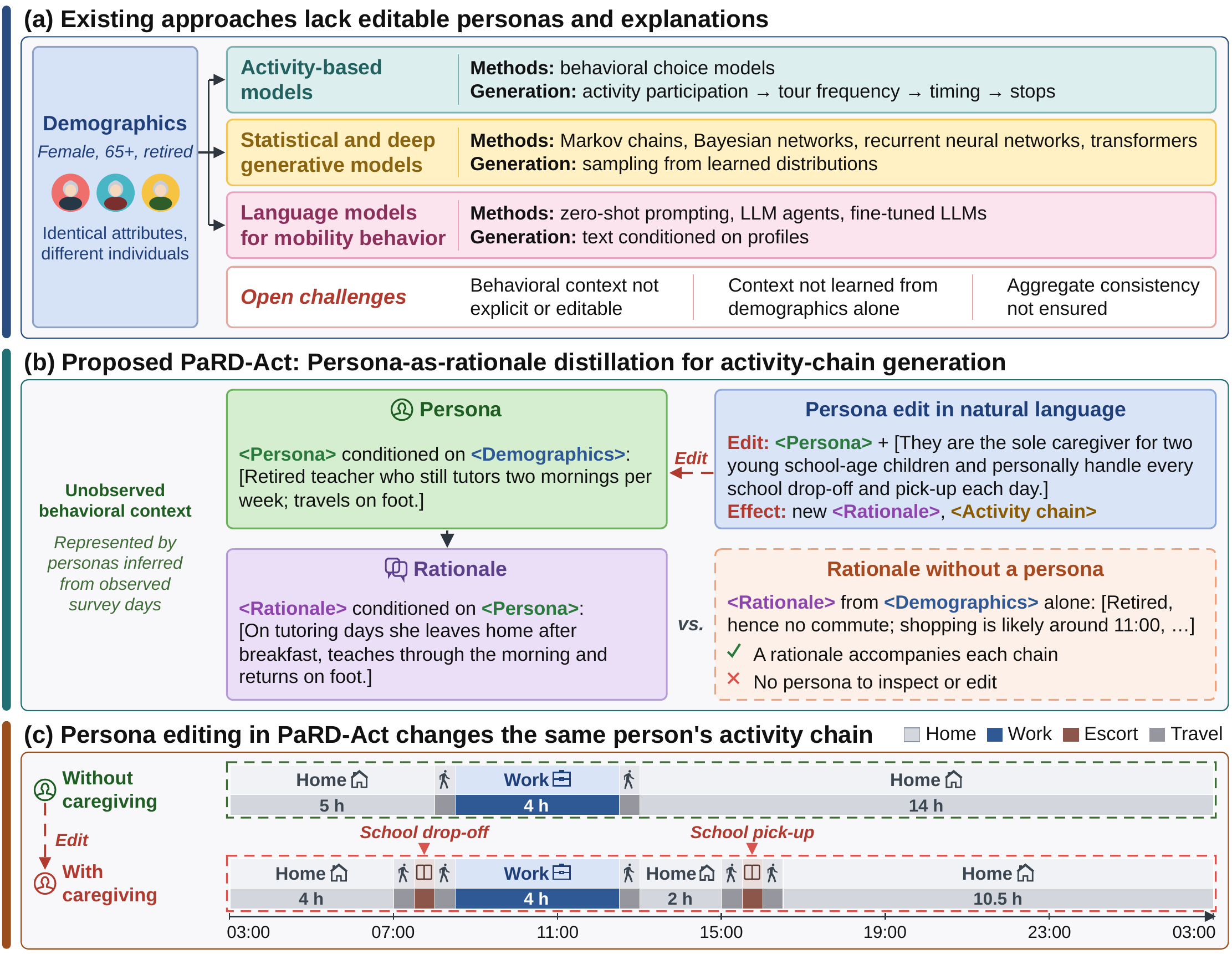}
\caption{PaRD-Act compared with existing activity-chain generators.}
\label{fig:concept}
\end{figure}

Language models can potentially capture such behavioral context through free-text personas, which can describe individual routines, preferences, and obligations \citep{argyle2023out,ge2024personahub}. Recent studies have applied profile-conditioned language models to generate daily activity chains and mobility trajectories \citep{mobagent2024,trajllm2025,wang2024llmob}, and generative agents use individual profiles, memories, and daily plans to simulate human activities  \citep{park2023generative}. However, plausible generated outputs do not necessarily align with observed travel behavior or satisfy temporal and spatial constraints. Studies of synthetic respondents have shown that language models can reproduce population-level averages but underestimate variation across individuals \citep{bisbee2024synthetic}. Related studies further indicate that demographic-conditioned language models may underrepresent the diversity of responses within population groups \citep{wang2025misportray}.  

Existing activity-chain generation approaches have not fully addressed three important challenges, which are summarized conceptually in Fig.~\ref{fig:concept}(a). First, behavioral representation remains limited because existing generators generally lack an explicit and editable description of behavioral context beyond structured demographic attributes. Second, observed activity chains provide a basis for inferring behavioral context, but existing approaches have not fully established how a generator can learn to produce this context from demographic attributes alone.
Third, generating realistic individual mobility patterns does not necessarily ensure consistency with the aggregate mobility patterns. For instance, a generator may produce realistic daily activity chains for individuals, but overestimate the ratio of people going to work in the morning across the population. These challenges motivate an activity-chain generator that explicitly represents behavioral context, learns behavioral explanations inferred from observed activity chains, and aligns generated schedules with population-level activity and travel patterns. 

This study proposes persona-as-rationale distillation for activity-chain generation (PaRD-Act), a teacher-student framework that combines explicit behavioral representation, survey-grounded reasoning distillation, and population-level alignment. Since behavioral context is not directly observed in HTS, a large \textit{teacher} uses abductive inference to construct a plausible persona and a corresponding rationale from the demographic attributes and observed activity chain of each survey respondent. The persona describes potential routines, preferences, and obligations, and the rationale explains how these characteristics relate to the observed activity chain. A compact \textit{student} then learns to generate the persona, rationale, and complete activity chain from demographic attributes alone through reasoning distillation \citep{zelikman2022star,hsieh2023distilling,ho2023teachers}. The generated personas can be modified to examine how specified behavioral conditions affect daily activity patterns. The framework further incorporates population-level alignment to improve agreement between generated activity chains and the aggregate behavioral patterns observed in HTS. Fig.~\ref{fig:concept} illustrates the proposed framework and its distinction from existing activity-chain generators. The main contributions of this study are as follows.

\begin{enumerate}[leftmargin=1.8em,label=(\arabic*)]

\item This study formulates demographic-conditioned activity-chain
generation with a natural-language persona that explicitly
represents latent behavioral context beyond structured demographic
attributes. The formulation separates persona, rationale, and
activity-chain generation, and enables the generation of daily
activity chains under different behavioral conditions through
persona editing.

\item This study develops a survey-grounded persona-as-rationale
distillation method that transfers behavioral explanations
inferred from observed activity chains to demographic-conditioned
generation. The probabilistic formulation connects teacher
inference and student generation through inversion and preserves
the observed conditional distribution of activity chains at the
population optimum.

\item This study introduces a population-level alignment method
to improve the consistency of generated activity chains with
observed aggregate patterns. The method minimizes discrepancies in hourly activity distributions, activity transitions, behavioral statistics, and origin-destination (OD) flows by selecting complete generated activity chains for individuals and repairing implausible school activities.

\end{enumerate}

The remainder of this paper is organized as follows. Section~\ref{sec:related} reviews related work on activity-chain generation, language models for mobility behavior, and reasoning distillation. Section~\ref{sec:method} formulates the problem and presents the PaRD-Act methodology. Section~\ref{sec:experimental-study} describes the experimental design, model configurations and baselines, and the evaluation metrics. Section~\ref{sec:experiments} reports the results, including comparisons with the baselines, ablation studies of the persona and rationale representations, and persona interventions. Section~\ref{sec:discussion} discusses the implications of the findings, and Section~\ref{sec:conclusion} concludes the paper.

\section{Related Work}\label{sec:related}

This section reviews the literature on activity-chain generation (Sections~\ref{sec:related-population}-\ref{sec:related-llm}, summarized in Table~\ref{tab:related}) and on distillation (Section~\ref{sec:related-distill}). Sections~\ref{sec:related-population} and~\ref{sec:related-chain} review activity-based, statistical, and deep generative approaches to activity-chain generation, and Section~\ref{sec:related-llm} reviews language models for mobility behavior. Section~\ref{sec:related-distill} covers reasoning distillation and persona-conditioned generation, which provide the methodological foundations of this study.

\subsection{ABMs for Activity-Chain Generation}
\label{sec:related-population}

Activity-based travel demand models represent daily travel behavior through interrelated decisions about activity participation, tour formation, timing, destinations, and travel modes. These decisions are typically modeled using behavioral choice models and scheduling constraints, with model parameters estimated or calibrated using HTS \citep{bowmanBenAkiva2001,ben2007activity,bhat1999activity,pinjari2011activity,castiglione2015primer}. DaySim and SACSIM \citep{bradley2010sacsim}, the CT-RAMP family \citep{vovsha2005activity,davidson2010ctramp}, TASHA \citep{miller2003tasha}, and ActivitySim \citep{activitysim2025platform} generate daily activity schedules through estimated choice models and scheduling constraints. MATSim typically starts with externally supplied activity plans that can be modified through replanning during simulation \citep{horni2016matsim}. These modeling systems commonly use synthetic populations that provide individual and household characteristics for activity-chain generation. Population synthesis methods, including iterative proportional fitting (IPF), iterative proportional updating (IPU), and probabilistic approaches, construct representative populations from census and survey data \citep{beckman1996ipf,ye2009ipu,farooq2013simulation,sun2015bayesnet}. Conventional ABMs represent behavioral context through observed individual and household characteristics, estimated choice probabilities, and stochastic variation. Hybrid choice models further incorporate latent psychological characteristics, such as attitudes and perceptions inferred from survey indicators \citep{benakiva2002hybrid}. However, these models generally represent behavioral factors through predefined variables and constraints rather than explicit and editable descriptions of individual behavioral context.

\subsection{Statistical and Deep Generative Models for Activity-Chain Generation}
\label{sec:related-chain}

Statistical activity-chain generators use observed travel data to model daily activity patterns and temporal relationships. Clustering methods identify recurrent daily activity patterns in HTS \citep{jiang2012clustering}, while time-varying Markov chains model activity transitions throughout the day \citep{wang2024tvmc}. Bayesian networks represent probabilistic dependencies among demographic, temporal, and travel variables to support activity-chain generation \citep{joubert2020bayesian}. Data-driven scheduling methods have also been developed to construct daily activity plans from observed survey data \citep{drchal2019scheduler}. IPF can be applied to adjust activity-chain sampling weights to match observed activity and travel distributions \citep{muller2014calibration}. Related approaches use demographic matching and weighted sampling to assign observed activity chains to individuals \citep{horl2021synthetic}. Deep generative models extend data-driven activity-chain generation by learning sequence dependencies and behavioral patterns from observed travel data. Recurrent neural network (RNN) and transformer-based models generate full-day activity chains, while recent approaches also account for dependencies among the schedules of household members \citep{liao2024deepactivity,deepcam2025}. Bidirectional recurrent models have been used to generate activity schedules from the Dutch national travel survey \citep{koushik2023schedule}, and variational autoencoders have been applied to generate daily schedules conditioned on  individual and household characteristics from the English National Travel Survey \citep{shone2025blackbox}.  Some deep generative activity-chain studies also use calibrated ABMs as regional references for aggregate OD and traffic outcomes rather than direct benchmarks of individual activity-chain realism \citep{liao2024deepactivity,deepcam2025}. These statistical and deep generative approaches capture temporal dependencies and variation in activity sequences, but the behavioral context associated with generated schedules generally remains implicit in the learned distributions. This limits the ability to explicitly specify and modify behavioral conditions associated with individual activity chains.

\subsection{Language Models for Mobility Behavior}
\label{sec:related-llm}

Large language models (LLMs) have been investigated for simulating human responses in survey research and behavioral choice \citep{aher2023using,argyle2023out}. However, generated responses may not fully reflect the diversity observed in human survey data. \citet{santurkar2023whose} found that LLM-generated responses are more representative of the opinions of certain demographic groups than those of the overall population. Similarly, LLM-generated responses can reproduce population averages but underestimate variation across respondents and distort relationships among survey variables \citep{bisbee2024synthetic}. When prompted to represent demographic or identity groups, language models may also underrepresent response diversity within these groups \citep{wang2025misportray}. These findings indicate that observed survey data are important for grounding and evaluating generated behavioral representations.

Language-model applications to mobility behavior have followed two main directions: inference-time prompting and model adaptation using mobility data. Inference-time prompting has been used to predict subsequent locations from historical visits \citep{wang2023llmmob,feng2024agentmove}, examine travel behavior and mode choices \citep{mo2026large}, and generate travel diaries from census and land-use information \citep{amin2025llmdiary}. Behavioral theories have also been incorporated into prompting procedures to represent mobility intentions \citep{shao2024cpb}, while language-model agents extend these approaches through individual profiles, memory, and planning mechanisms \citep{wang2024llmob,mobagent2024,trajllm2025}. These methods demonstrate how natural-language descriptions and contextual information can support mobility generation, although they generally depend on language-model inference for individual predictions or schedules. Model adaptation provides another approach by transferring  observed mobility patterns into trained generative models. Open-weight language models fine-tuned on travel-survey data have been used to synthesize travel records and daily activity patterns from individual attributes \citep{bhandari2024urban,zhang2024agentic}. Transformer-based models trained on mobility trajectories reproduce spatial and temporal statistics without requiring natural-language prompts during generation \citep{haydari2026mobilitygpt}. Other studies use coding agents to construct interpretable mobility-generation heuristics and evaluate them against observed mobility patterns \citep{mobevolve2026}. These studies extend language-model applications beyond direct prompting and demonstrate alternative ways to generate mobility patterns from learned models.

However, existing approaches differ in their ability to represent behavioral context explicitly and support efficient activity-chain generation. Inference-time prompting allows behavioral conditions to be expressed in natural language, but repeated language-model inference can increase computational costs when generating large numbers of activity chains. Trained generative models can reduce this dependence, but these approaches generally do not infer personas and rationales from observed activity chains and transfer these explanations to demographic-conditioned generation. These limitations motivate a survey-grounded distillation framework that transfers behavioral explanations inferred from observed activity chains to a compact generator conditioned on demographic attributes. 

\subsection{Reasoning Distillation and Persona-Conditioned Generation}
\label{sec:related-distill}

Knowledge distillation transfers information from a large teacher model to a smaller student model through supervision from teacher-generated outputs \citep{hinton2015distilling}. Generalized distillation connects knowledge distillation with privileged-information learning, where additional information is available during training but not during inference \citep{vapnik2009lupi,lopezpaz2016unifying}. Context distillation applies a related principle to language models that allows students to learn to reproduce teacher responses without access to the original context during inference \citep{snell2022context}. These approaches show how information available during training can support models with more limited inference inputs. Chain-of-thought prompting further demonstrates that intermediate reasoning steps can improve the performance of LLMs on reasoning tasks \citep{wei2022cot}. Reasoning distillation extends this idea by using intermediate explanations to supervise smaller models rather than relying on final outputs alone. STaR uses target-conditioned rationalization, in which the model uses a known answer to construct a reasoning path \citep{zelikman2022star}. Step-by-step distillation trains compact students on natural-language rationales generated by larger teachers \citep{hsieh2023distilling}, while symbolic chain-of-thought distillation examines the transfer of reasoning traces to smaller models \citep{li2023scotd,shridhar2022distilling}. Related studies investigate correctness filtering, teacher-generated explanations, task specialization, and general instruction-following to improve student performance through reasoning distillation \citep{ho2023teachers,magister2023teaching,fu2023specializing,mukherjee2023orca}.  These studies establish intermediate reasoning as a source of supervision for compact models, although their primary applications concern question answering, instruction following, and symbolic reasoning. Activity-chain generation presents a different problem because the intermediate explanations must represent behavioral differences among individuals with similar demographic characteristics.

Natural-language personas can represent behavioral context through descriptions of individual routines, preferences, and obligations beyond structured demographic attributes. Early dialogue models used persona descriptions to improve the consistency of generated responses \citep{zhang2018persona}, and large persona collections extended this approach to diverse synthetic profiles \citep{ge2024personahub}. Generative agents further incorporated individual profiles, memory, and planning mechanisms to simulate daily activities \citep{park2023generative}. However, the effects of persona conditioning depend on how these descriptions are constructed. Sociodemographic prompting can produce different responses depending on the wording of demographic descriptions and the language model used \citep{beck2024sociodemographic}. Demographic personas explain a limited share of variation in human annotations in some applications \citep{hu2024persona}, whereas free-text backstories have been investigated as richer representations of survey subpopulations \citep{moon2024virtual}. Transportation studies have also introduced data-derived personas to represent travel preferences and support mode and route choice generation \citep{liu2026persona,liu2026dual}, while related work uses language-model-generated personas derived from survey records to condition synthetic population generation \citep{qin2026semapop}. Controllable text generation provides another approach through control codes and auxiliary attribute models that guide outputs toward specified characteristics \citep{keskar2019ctrl,dathathri2020pplm}. These studies demonstrate that natural-language descriptions can influence generated responses and choices, but this influence alone does not establish whether the descriptions reflect observed behavior.

A key question is how behavioral context can be inferred from observed activity chains and transferred to a generator conditioned on demographic attributes alone. Abductive reasoning provides a way to construct plausible explanations for observed outcomes \citep{bhagavatula2020abductive}. Concept bottleneck models illustrate how explicit and editable intermediate representations can support controlled changes in model predictions \citep{koh2020concept}. PaRD-Act combines these ideas by inferring plausible personas and rationales from observed activity chains and transferring them to a compact generator conditioned on demographic attributes. The generated persona provides an explicit and editable representation of behavioral context that can be modified to examine changes in daily activity schedules.

Table~\ref{tab:related} compares the reviewed approaches across five characteristics: complete activity-chain generation (AC), grounding in real paired data (RPD), explicit persona representation (EPR), deployable generation (DG), and validation using observed travel flows (FV). Complete activity chains include activity type, start time, duration, destination zone, and travel mode for each activity. A deployable generator produces activity chains for new demographic inputs using its trained parameters without requiring external language-model application programming interface (API) calls. Partial marks indicate incomplete support for a characteristic or dependence on additional components, while Prompt indicates a persona supplied at generation time rather than learned by the generator. The comparison summarizes the capabilities and remaining limitations of existing activity-chain generation approaches.

\begin{table}[pos=t, width=0.99\textwidth]
\caption{Comparison of related approaches. AC = complete activity-chain generation, RPD = grounding in real paired data, EPR = explicit persona representation, DG = deployable generation, FV = validation using observed travel flows.}
\label{tab:related}
\centering
\footnotesize
\setlength{\tabcolsep}{3pt}
\begin{tabular}{>{\raggedright\arraybackslash}p{0.15\linewidth}>{\raggedright\arraybackslash}p{0.29\linewidth}cccccccc}
\toprule
 & & \multicolumn{4}{c}{AC} & & & & \\
\cmidrule(lr){3-6}
Category & Approach & \makecell{Activity\\type} & Timing & \makecell{Destination\\zone} & \makecell{Travel\\mode} & RPD & EPR & DG & FV \\
\midrule
ABMs & ABM systems \citep{bradley2010sacsim,activitysim2025platform} & \checkmark & \checkmark & \checkmark & \checkmark & \checkmark & No & \checkmark & \checkmark \\
\midrule
Statistical and deep generative models & Marginal and IPF-based activity-chain sampling \citep{muller2014calibration,horl2021synthetic} & \checkmark & \checkmark & \checkmark & \checkmark & \checkmark & No & \checkmark & Partial \\
 & Markov and Bayesian-network chain generation \citep{wang2024tvmc,joubert2020bayesian} & \checkmark & Partial & No & \checkmark & \checkmark & No & \checkmark & No \\
 & Deep generative activity-chain models \citep{liao2024deepactivity,deepcam2025,shone2025blackbox,shone2025synthesising} & \checkmark & \checkmark & Partial & Partial & \checkmark & No & \checkmark & Partial \\
\midrule
Language models for mobility behavior & Zero-shot LLM travel diaries \citep{amin2025llmdiary} & \checkmark & \checkmark & No & \checkmark & No & Prompt & No & No \\
 & LLM travel-diary agents \citep{wang2024llmob,mobagent2024,trajllm2025} & \checkmark & \checkmark & \checkmark & Partial & Partial & Prompt & No & Partial \\
 & Fine-tuned LLM generators \citep{bhandari2024urban,zhang2024agentic} & \checkmark & \checkmark & No & No & \checkmark & Prompt & \checkmark & No \\
 & MobEvolve \citep{mobevolve2026} & \checkmark & \checkmark & \checkmark & No & \checkmark & No & \checkmark & No \\
\midrule
This study & PaRD-Act & \checkmark & \checkmark & \checkmark & \checkmark & \checkmark & \checkmark & \checkmark & \checkmark \\
\bottomrule
\end{tabular}
\end{table}

\begin{enumerate}[leftmargin=1.8em,label=(\arabic*)]

\item Existing activity-based, statistical, and deep generative models can produce full-day activity chains and reproduce observed travel patterns, but generally represent behavioral context through predefined attributes, behavioral specifications, or learned distributions. These approaches lack explicit and editable natural-language representations of the behavioral context associated with individual activity chains, which limits the ability to examine behavioral differences beyond structured demographic attributes.

\item Persona-conditioned models use natural-language descriptions to represent behavioral context, but these representations are not necessarily learned from observed activity chains. Reasoning distillation provides a way to transfer teacher-generated explanations to compact models. However, existing studies have not fully addressed how to infer personas and rationales from observed activity chains and use them to supervise a compact generator that produces complete daily activity chains from demographic attributes alone.

\item Existing activity-chain generators can produce plausible
individual schedules, but generated activity and travel patterns
may still differ from those observed in HTS at the population
level. A remaining challenge is to improve consistency with
observed population-level patterns while retaining complete
daily activity chains at the individual level.

\end{enumerate}

These limitations motivate a framework that integrates explicit behavioral representation, survey-grounded reasoning distillation, and population-level alignment for demographic-conditioned activity-chain generation.

\section{Methodology}\label{sec:method}
\begin{figure}[pos=t, width=0.99\textwidth]
\centering
\includegraphics[width=0.99\linewidth]{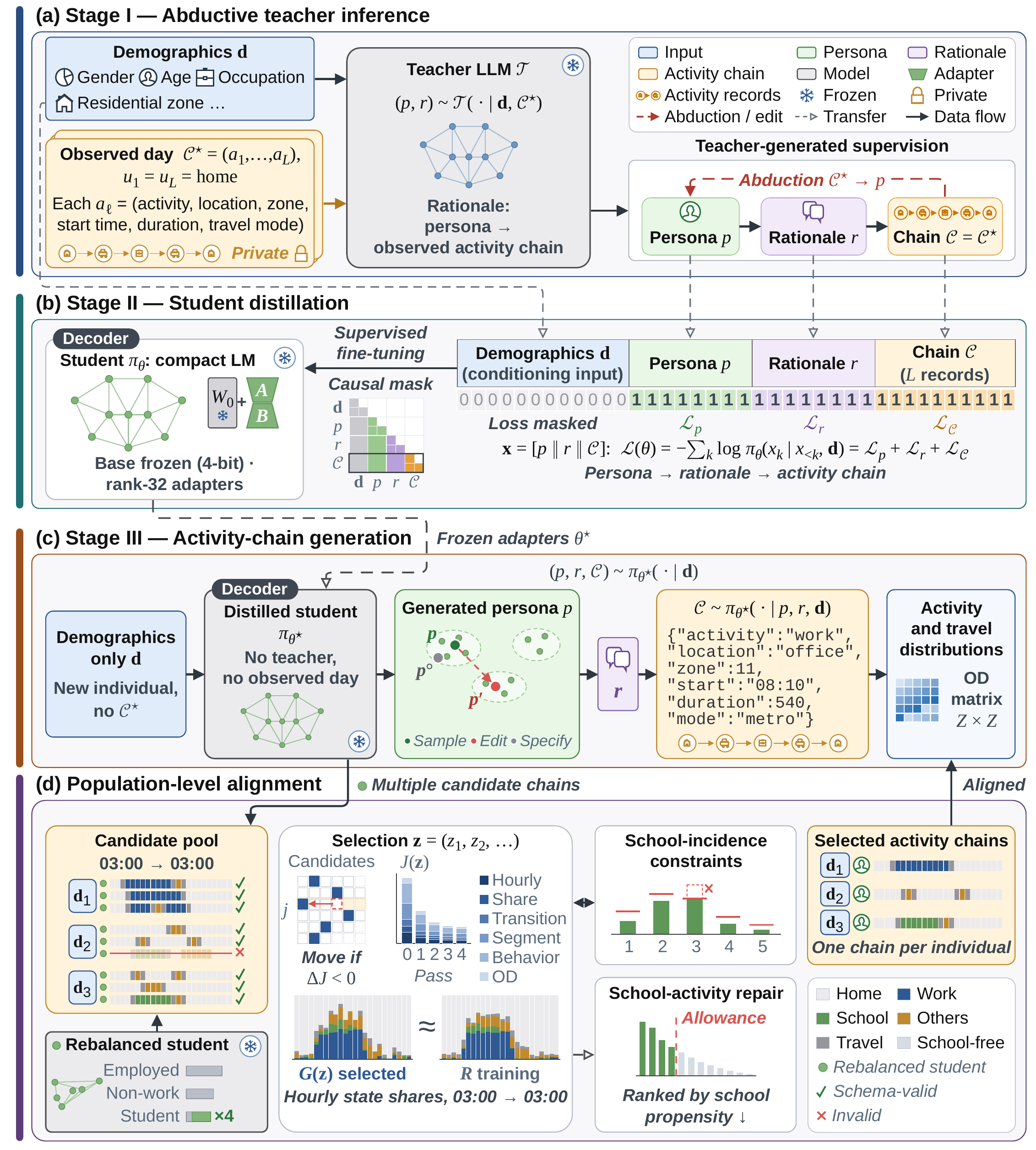}
\caption{Overall framework of PaRD-Act.}
\label{fig:framework}
\end{figure}

This section presents the proposed PaRD-Act framework. Fig.~\ref{fig:framework} illustrates the three stages of persona-as-rationale distillation and the subsequent population-level alignment. The methodology begins with the problem formulation and persona-based model, followed by the teacher-student distillation procedure. Population-level alignment then refines the generated activity chains to improve consistency with aggregate activity and travel patterns observed in HTS.

\subsection{Problem Formulation and Persona-based Model}
\label{sec:method-problem}

The proposed framework generates daily activity chains from demographic attributes and uses natural-language personas to explicitly represent latent behavioral context. Let $\mathbf{d}\in\mathcal{X}$ denote an individual's demographic attributes, such as gender, age, residential zone, occupation, and driving-license status. The regional survey schema determines the attribute space $\mathcal{X}$, which may differ across regions. Let $n$ denote the number of surveyed respondents indexed by $i$, each with demographic attributes $\mathbf{d}_i$ and observed activity chain $\mathcal{C}_i^{\star}$, where the star distinguishes observed from generated activity chains. The pairs in the survey sample $\{(\mathbf{d}_i,\mathcal{C}_i^{\star})\}_{i=1}^{n}$ are treated as independent draws from the joint distribution $\Pr(\mathbf{d},\mathcal{C})$ of demographic attributes and activity chains in the surveyed population. The corresponding conditional distribution $\Pr(\mathcal{C}\mid\mathbf{d})$ gives the activity chains of individuals with demographic attributes $\mathbf{d}$. The generation target is a complete travel-day activity chain, defined in Definition~\ref{def:chain}, and its schema validity is specified in Definition~\ref{def:valid}.

\begin{definition}[Activity chain]\label{def:chain}
An activity chain is an ordered sequence $\mathcal{C}=(a_1,a_2,\ldots,a_L)$ of $L$ activity records. Each record $a_\ell=(u_\ell,v_\ell,g_\ell,\tau_\ell,\delta_\ell,m_\ell)$ specifies the activity type $u_\ell$, location type $v_\ell$, zone $g_\ell$, start time $\tau_\ell$, duration $\delta_\ell$, and travel mode $m_\ell$ of the preceding trip, except that the first record carries no travel mode. The travel day spans 03:00 to 03:00 on the following day, which allows the final home activity to extend across midnight within a single record. The set of all such sequences is denoted by $\mathcal{S}$.
\end{definition}

\begin{definition}[Schema validity]\label{def:valid}
With start times measured in minutes from 03:00, let $t_\ell=\tau_\ell-\tau_{\ell-1}-\delta_{\ell-1}$ denote the time available for the trip preceding activity $\ell$. A chain is schema-valid when it belongs to
\begin{equation}
\mathcal{V}=\Big\{\mathcal{C}\in\mathcal{S}:\ u_1=u_L=\mathrm{home},\ \ \tau_1\ge 0,\ \ \tau_L+\delta_L\le 1{,}440,\ \ t_\ell\ge 0\ \ \text{for all }\ell\ge 2\Big\},
\label{eq:valid}
\end{equation}
which requires the chain to begin and end at home, start no earlier than 03:00, avoid activity overlaps, and end within the 1,440-minute travel day.
\end{definition}

The learning problem is to train a generator using the survey sample that satisfies three requirements. First, individual-level fidelity requires the generator to approximate the conditional distribution of activity chains given demographic attributes. Second, controllability requires the generator to explicitly represent the behavioral context not fully captured by demographic attributes, which allows behavioral conditions to be specified by modifying this representation. Third, population-level fidelity requires the generated activity chains to reproduce the aggregate activity and travel patterns observed in HTS. These requirements are difficult to satisfy jointly because demographic attributes do not uniquely determine daily activity chains. Respondents with identical $\mathbf{d}$ may follow different activity chains. Although a generator based on $\Pr(\mathcal{C}\mid\mathbf{d})$ can capture this variation, it does not explicitly represent the routines, preferences, and obligations associated with different activity patterns. The proposed framework combines a persona-based formulation with persona-as-rationale distillation to represent this behavioral context, followed by population-level alignment to improve consistency with aggregate survey patterns.

Let $\Sigma$ denote the language-model vocabulary and $\Sigma^{*}$ the set of all finite token sequences over $\Sigma$. Behavioral context is represented by a free-text persona $p\in\Sigma^{*}$ and a natural-language rationale $r\in\Sigma^{*}$, as specified in Definition~\ref{def:persona}.

\begin{definition}[Persona and rationale]\label{def:persona}
A persona $p\in\Sigma^{*}$ is a natural-language description of an individual's behavioral context. This context includes routines, work arrangements, household obligations, and preferences not fully captured by $\mathbf{d}$ that may influence daily activity patterns. A rationale $r\in\Sigma^{*}$ is a natural-language explanation of how the persona $p$ and demographic attributes $\mathbf{d}$ relate to the activity chain $\mathcal{C}$. Neither the persona nor the rationale is observed in the survey, so both are treated as latent representations.
\end{definition}
The persona is introduced as a latent variable $P$, with realizations $p$, to represent behavioral variation among individuals with similar demographic attributes. The joint distribution of the persona and activity chain is expressed as
\begin{equation}
\Pr(\mathcal{C},P\mid\mathbf{d})
=
\Pr(P\mid\mathbf{d})
\Pr(\mathcal{C}\mid P,\mathbf{d}),
\label{eq:latent}
\end{equation}
where $\Pr(P\mid\mathbf{d})$ represents the distribution of behavioral contexts conditional on demographic attributes, and $\Pr(\mathcal{C}\mid P,\mathbf{d})$ represents the distribution of activity chains conditional on the persona and demographic attributes.

The student generator uses a single autoregressive language model to generate the persona, rationale, and activity chain sequentially, with the rationale serving as an intermediate explanation. The joint distribution is expressed as
\begin{equation}
\pi_\theta(p,r,\mathcal{C}\mid\mathbf{d})
=
\underbrace{\pi_\theta(p\mid\mathbf{d})}_{\text{persona component}}\;
\underbrace{\pi_\theta(r\mid p,\mathbf{d})}_{\text{rationale component}}\;
\underbrace{\pi_\theta(\mathcal{C}\mid p,r,\mathbf{d})}_{\text{chain component}},
\label{eq:generation-factorization}
\end{equation}
where $\pi_\theta$ denotes the student generator, and $\theta$ denotes its trainable parameters.

The three components correspond to successive text spans generated by a single decoder, each conditioned on the demographic attributes and all preceding spans. The full generator $\pi_{\mathrm{PR}}$ includes all three components, while the reduced generators $\pi_{\mathrm{R}}$ and $\pi_{\mathrm{C}}$ omit the persona component and both explanatory components, respectively. The student generator supports two generation modes that share the same rationale and chain components. In the persona-generation mode, the model generates the persona, rationale, and activity chain sequentially from demographic attributes alone. In the persona-conditioned mode, the model bypasses the persona component and generates the rationale and activity chain conditional on a supplied persona. The two modes are expressed as
\begin{align}
(p,r,\mathcal{C})&\sim\pi_\theta(\cdot\mid\mathbf{d}),
\label{eq:deployment}\\
(r,\mathcal{C})&\sim\pi_\theta(\cdot\mid\mathbf{d};\,p')
=\pi_\theta(r\mid p',\mathbf{d})\,\pi_\theta(\mathcal{C}\mid p',r,\mathbf{d}),
\label{eq:intervention}
\end{align}
where $p'$ denotes the supplied persona, and $\pi_\theta(\cdot\mid\mathbf{d};\,p')$ denotes the joint conditional distribution of the rationale and activity chain given the demographic attributes and supplied persona.

The supplied persona can be specified for a scenario or obtained by modifying a persona generated in the persona-generation mode. This allows the framework to examine how changes in specified behavioral conditions affect generated activity chains.

\subsection{Persona-as-Rationale Distillation}
\label{sec:method-personalrationale}

The proposed framework uses three stages for persona-as-rationale distillation, summarized in Algorithm~\ref{alg:pard}. Stage I uses abductive teacher inference to infer plausible personas and rationales from observed activity chains. Stage II trains the student to approximate the teacher-induced joint distribution of personas, rationales, and activity chains using survey data. Stage III uses the trained student to generate candidate activity chains through the persona-generation and persona-conditioned modes for subsequent population-level alignment.

\begin{algorithm}[!ht]
\caption{Persona-as-rationale distillation method.}
\label{alg:pard}
\begin{algorithmic}[1]
\Require Survey sample $\{(\mathbf{d}_i,\mathcal{C}_i^{\star})\}_{i=1}^{n}$, frozen teacher $\mathcal{T}$, student initialization $\theta_0$, demographic attributes $\{\mathbf{d}_j\}$ of the individuals
\Ensure Trained student $\pi_{\theta^\star}$, generated activity chains $\{\mathcal{C}_j\}$
\For{$i=1,\ldots,n$} \Comment{Stage I: abductive teacher inference}
  \State $(p_i,r_i)\sim\mathcal{T}(\cdot\mid\mathbf{d}_i,\mathcal{C}_i^{\star})$ \Comment{Persona and rationale, Eq.~\eqref{eq:teacher}}
\EndFor
\State $\mathcal{D}\gets\{(\mathbf{d}_i,\,[\,p_i\,\|\,r_i\,\|\,\mathcal{C}_i^{\star}\,])\}_{i=1}^{n}$ \Comment{Serialized training targets}
\State $\theta^\star\gets\arg\max_\theta\sum_{i}\log\pi_\theta(p_i,r_i,\mathcal{C}_i^{\star}\mid\mathbf{d}_i)$ \Comment{Stage II: student distillation, Eqs.~\eqref{eq:objective} and \eqref{eq:loss}}
\For{each target individual $j$} \Comment{Stage III: activity-chain generation}
  \State $(p_j,r_j,\mathcal{C}_j)\sim\pi_{\theta^\star}(\cdot\mid\mathbf{d}_j)$ \Comment{Persona-generation mode, Eq.~\eqref{eq:deployment}}
  \State or $(r_j,\mathcal{C}_j)\sim\pi_{\theta^\star}(\cdot\mid\mathbf{d}_j;\,p'_j)$ for a supplied persona $p'_j$ \Comment{Persona-conditioned mode, Eq.~\eqref{eq:intervention}}
\EndFor
\State Align $\{\mathcal{C}_j\}$ with survey aggregates \Comment{Population-level alignment, Eq.~\eqref{eq:selection-objective}}
\end{algorithmic}
\end{algorithm}

Stage I uses a large open-weight language model as a teacher to generate a persona and rationale from the demographic attributes $\mathbf{d}$ and observed activity chain $\mathcal{C}^{\star}$ of each surveyed respondent,
\begin{equation}
(p,r)
\sim
\mathcal{T}
\left(
\cdot\mid\mathbf{d},\mathcal{C}^{\star}
\right),
\label{eq:teacher}
\end{equation}
where $\mathcal{T}$ denotes the teacher output distribution.

The teacher instruction follows target-conditioned rationalization \citep{zelikman2022star}. It requires the teacher to infer a plausible persona from the observed activity chain and generate a rationale explaining how the persona could account for the observed activities. The instruction specifies the content and length of both components, regional location vocabulary, English output, and separate \texttt{<persona>} and \texttt{<reasoning>} blocks. The teacher processes each respondent independently using only the corresponding demographic attributes and observed activity chain. Fig.~\ref{fig:box-prompt} presents the system instruction.

\par\medskip
\noindent\begin{minipage}{0.99\linewidth}
\exbox{inpblueln}{inpblue}{System instruction: abductive rationalization}{%
You are a mobility-behavior analyst for a given region, shown a survey respondent's demographics and their real observed 24-hour activity-travel chain. Infer the single most plausible latent lifestyle persona that would \emph{explain} this person living this day, a within-person common cause, then narrate why that persona produces the day. The \emph{persona} is a concrete standalone profile (occupation, household, values, routine, travel habits) of 2-4 sentences; the \emph{reasoning} is short flowing prose that treats the day as evidence, framed as ``such a person would\ldots''. Use the region's location vocabulary and write in English.}\\[4pt]
\exbox{reasongreenln}{reasongreen}{Required output: two delimited fields}{%
\texttt{<persona>}~concise lifestyle profile~\texttt{</persona>}\\[2pt]
\texttt{<reasoning>}~persona\,$\rightarrow$\,day explanation~\texttt{</reasoning>}}
\casboxcaption\captionof{figure}{Teacher system prompt used to generate the persona-rationale supervision.}
\label{fig:box-prompt}
\end{minipage}
\par\medskip

The instruction specifies that the persona precedes the rationale, and the teacher distribution is factorized using the chain rule of probability as follows,
\begin{equation}
\mathcal{T}(p,r\mid\mathbf{d},\mathcal{C}^{\star})
=
\underbrace{\mathcal{T}(p\mid\mathbf{d},\mathcal{C}^{\star})}_{\text{abduction}}
\;
\underbrace{\mathcal{T}(r\mid p,\mathbf{d},\mathcal{C}^{\star})}_{\text{rationale}},
\label{eq:teacher-factor}
\end{equation}
where $\mathcal{T}(p\mid\mathbf{d},\mathcal{C}^{\star})$ is the abductive persona distribution, which infers a plausible persona from the observed activity chain, and $\mathcal{T}(r\mid p,\mathbf{d},\mathcal{C}^{\star})$ is the forward rationale distribution, which explains how the inferred persona could give rise to the observed activity chain.

Stage II trains the student on the dataset $\mathcal{D}$, which pairs each respondent's demographic attributes and observed activity chain with the persona and rationale inferred in Stage I. The survey distribution and teacher inference define the following joint distribution:
\begin{equation}
\Pr_{\mathcal{T}} (\mathbf{d},p,r,\mathcal{C})
=
\Pr(\mathbf{d})\,\Pr(\mathcal{C}\mid\mathbf{d})\,\mathcal{T}(p,r\mid\mathbf{d},\mathcal{C}),
\label{eq:target-joint}
\end{equation}
where $\Pr_{\mathcal{T}}$ denotes the teacher-induced joint distribution, $\Pr(\mathbf{d})$ denotes the marginal distribution of demographic attributes in the surveyed population, and $\Pr(\mathcal{C}\mid\mathbf{d})$ denotes the conditional distribution of activity chains given demographic attributes.

The student is a compact open-weight language model trained using Quantized Low-Rank Adaptation (QLoRA). The quantized base model remains frozen, while only the low-rank adapters are optimized, so $\theta$ denotes the trainable adapter parameters \citep{dettmers2023qlora,hu2022lora}. The student approximates the teacher-induced conditional distribution through maximum-likelihood training, which is implemented through the token-level causal language-modeling loss. Each training target is serialized as a token sequence $\mathbf{x}=(x_1,\ldots,x_N)=[\,p\,\|\,r\,\|\,\mathcal{C}\,]$, which concatenates the teacher-generated persona, rationale, and observed activity chain in that order. The maximum-likelihood objective and corresponding token-level loss are defined as follows:
\begin{align}
\theta^\star
&=
\arg\max_{\theta}
\;
\mathbb{E}_{(\mathbf{d},p,r,\mathcal{C})\sim\mathcal{D}}
\left[
\log
\pi_\theta
\left(
p,r,\mathcal{C}\mid\mathbf{d}
\right)
\right],
\label{eq:objective}\\
\begin{split}
\mathcal{L}(\theta)
&=
-\sum_{k=1}^{N}
\log
\pi_\theta
\left(
x_k\mid x_{<k},\mathbf{d}
\right)\\
&=
\underbrace{\big(-\log\pi_\theta(\mathbf{x}_p\mid\mathbf{d})\big)}_{\mathcal{L}_p}
\;+\;
\underbrace{\big(-\log\pi_\theta(\mathbf{x}_r\mid\mathbf{x}_p,\mathbf{d})\big)}_{\mathcal{L}_r}
\;+\;
\underbrace{\big(-\log\pi_\theta(\mathbf{x}_{\mathcal{C}}\mid\mathbf{x}_p,\mathbf{x}_r,\mathbf{d})\big)}_{\mathcal{L}_{\mathcal{C}}},
\end{split}
\label{eq:loss}
\end{align}
where the expectation in Eq.~\eqref{eq:objective} denotes the empirical average over $\mathcal{D}$, and $\theta^\star$ denotes the fitted parameters. The loss $\mathcal{L}(\theta)$ sums the negative log-likelihood over the $N$ target tokens, with $x_{<k}$ denoting the tokens preceding position $k$.

The causal mask restricts each token to preceding tokens, so the serialization order determines the conditioning relationships among the persona, rationale, and activity-chain spans $\mathbf{x}_p$, $\mathbf{x}_r$, and $\mathbf{x}_{\mathcal{C}}$. The chain rule of probability decomposes the token-level loss into three components corresponding to Eq.~\eqref{eq:loss}. The terms $\mathcal{L}_p$, $\mathcal{L}_r$, and $\mathcal{L}_{\mathcal{C}}$ represent the negative log-likelihoods of the persona given demographic attributes, the rationale given the persona and demographic attributes, and the activity chain given both explanatory components and demographic attributes, respectively. The trainer normalizes the summed loss by the total number of target tokens in each batch, excluding demographic input tokens.

The serialization order also determines how the learned components interact during generation. If the activity chain preceded the persona and rationale, the activity chain would be generated from demographic attributes alone, while the explanations would depend on the generated chain. In PaRD-Act, the persona and rationale precede the activity chain and condition its generation. This ordering supports the persona-conditioned mode of Eq.~\eqref{eq:intervention}, where a supplied persona can influence the generated activity chain. The three components share a single likelihood objective without a separate inference network for the persona. During training, the observed activity chain serves as the target of the final component, conditioned on the teacher-generated persona and rationale. During generation, the student produces all three components from demographic attributes without access to the observed chain. Although training uses individual survey records, the maximum-likelihood objective fits a joint conditional distribution of personas, rationales, and activity chains across the surveyed population, as given in Eqs.~\eqref{eq:pistar} and \eqref{eq:marginal-consistency}.
\begin{align}
\pi^{\star}(p,r,\mathcal{C}\mid\mathbf{d})
&=
\Pr(\mathcal{C}\mid\mathbf{d})\,\mathcal{T}(p,r\mid\mathbf{d},\mathcal{C}),
\label{eq:pistar}\\
\sum_{p,r}\pi^{\star}(p,r,\mathcal{C}\mid\mathbf{d})
&=
\Pr(\mathcal{C}\mid\mathbf{d})
\qquad\text{for every }\mathbf{d}\text{ with }\Pr(\mathbf{d})>0,
\label{eq:marginal-consistency}
\end{align}
where $\pi^{\star}$ denotes the population-optimal conditional distribution.

This establishes marginal consistency with the observed conditional activity-chain distribution and satisfies the individual-level fidelity requirement at the unrestricted population optimum. The information from observed activity chains encoded in the teacher-generated persona and rationale affects the intermediate representations but does not alter the activity-chain marginal. The population optimum in Eq.~\eqref{eq:pistar} defines a joint conditional distribution over the persona, rationale, and activity chain, whereas the student generates these as three successive spans through its persona, rationale, and chain components. The corresponding conditional distributions are obtained by marginalizing and conditioning the joint distribution:
\begin{align}
\pi^{\star}(p\mid\mathbf{d})
&=
\sum_{\mathcal{C}} \Pr(\mathcal{C}\mid\mathbf{d})\,\mathcal{T}(p\mid\mathbf{d},\mathcal{C}),
\label{eq:persona-prior}\\
\pi^{\star}(r\mid p,\mathbf{d})
&=
\frac{\sum_{\mathcal{C}} \Pr(\mathcal{C}\mid\mathbf{d})\,\mathcal{T}(p,r\mid\mathbf{d},\mathcal{C})}
{\sum_{\mathcal{C}} \Pr(\mathcal{C}\mid\mathbf{d})\,\mathcal{T}(p\mid\mathbf{d},\mathcal{C})},
\label{eq:rationale-head}\\
\pi^{\star}(\mathcal{C}\mid p,r,\mathbf{d})
&=
\frac{\Pr(\mathcal{C}\mid\mathbf{d})\,\mathcal{T}(p,r\mid\mathbf{d},\mathcal{C})}
{\sum_{\mathcal{C}'} \Pr(\mathcal{C}'\mid\mathbf{d})\,\mathcal{T}(p,r\mid\mathbf{d},\mathcal{C}')},
\label{eq:bayes-inversion}
\end{align}
where $\mathcal{T}(p\mid\mathbf{d},\mathcal{C})$ denotes the teacher persona marginal, and $\mathcal{C}'$ indexes activity chains in the final denominator. The sums extend over all possible activity chains. The conditional distributions require positive denominators, corresponding to personas and persona-rationale pairs with positive probability under $\pi^{\star}$.

Eq.~\eqref{eq:persona-prior} expresses the persona component as a mixture of teacher-inferred personas across observed activity chains conditional on demographic attributes, with each chain weighted by $\Pr(\mathcal{C}\mid\mathbf{d})$. Eq.~\eqref{eq:rationale-head} defines the corresponding rationale distribution conditional on the sampled persona and demographic attributes. The persona-generation mode therefore samples from the teacher-induced persona mixture without requiring an observed activity chain. Eq.~\eqref{eq:bayes-inversion} expresses the optimal chain component through Bayes inversion of the teacher-induced joint distribution. The teacher infers personas and rationales from observed activity chains, while the student learns the reverse conditional relationship for activity-chain generation. This relationship provides the probabilistic basis for generating activity chains conditional on inferred or supplied personas. Stage II trains the student using teacher-generated explanations, whereas the persona-generation mode generates personas and rationales from the fitted student distribution. The resulting activity-chain marginal averages over these student-generated representations, expressed as
\begin{equation}
\pi_{\theta^\star}(\mathcal{C}\mid\mathbf{d})
=
\sum_{p,r}\pi_{\theta^\star}(p,r\mid\mathbf{d})\,\pi_{\theta^\star}(\mathcal{C}\mid p,r,\mathbf{d}).
\label{eq:free-marginal}
\end{equation}

Stage III uses the fitted student to generate activity chains from demographic attributes alone or conditional on a supplied persona. In the persona-generation mode of Eq.~\eqref{eq:deployment}, the student generates $(p,r,\mathcal{C})$ sequentially from $\mathbf{d}$. The generated activity chains are evaluated using their activity records, with validity determined by $\mathcal{V}$ in Eq.~\eqref{eq:valid}. The corresponding personas and rationales are retained for inspection. In the persona-conditioned mode of Eq.~\eqref{eq:intervention}, the student generates the rationale and activity chain conditional on a supplied persona. The framework evaluates the response of generated activity chains to persona conditioning through an outcome functional $f:\mathcal{S}\to\mathbb{R}$, such as the number of work activities or the share of car trips. The response to a supplied persona $p'$ is measured relative to a control persona $p^{\circ}$ that specifies no activity, travel mode, destination, or time-use constraint:
\begin{equation}
\Delta_f(p',\mathbf{d})
=
\mathbb{E}\big[f(\mathcal{C})\mid\mathbf{d};\,p'\big]
-
\mathbb{E}\big[f(\mathcal{C})\mid\mathbf{d};\,p^{\circ}\big],
\label{eq:response}
\end{equation}
where $\Delta_f(p',\mathbf{d})$ measures the response relative to the control persona, with both expectations evaluated under the persona-conditioned mode of Eq.~\eqref{eq:intervention} using the same decoding configuration. The persona is inert when the conditional distribution of activity chains is independent of the supplied persona, in which case $\Delta_f=0$ for every $f$. A response in the direction specified by the edit provides evidence of directional control over the outcome $f$.

\subsection{Population-Level Alignment}
\label{sec:method-calibration}
Activity chains generated for individual demographic profiles may not reproduce aggregate activity and travel patterns observed in the survey. The proposed framework addresses this population-level fidelity requirement through rebalanced student training, candidate selection, and school-activity repair. The maximum-likelihood objective assigns equal weight to surveyed person-day records, which may limit the representation of activity patterns associated with underrepresented groups, particularly students. Rebalanced training increases the representation of these groups, while candidate selection and school-activity repair improve agreement with aggregate statistics from the training survey, as illustrated in panel (d) of Fig.~\ref{fig:framework}. This alignment serves a similar purpose to IPF and IPU in conventional synthetic population generation \citep{beckman1996ipf,ye2009ipu}.

The marginal consistency result in Eq.~\eqref{eq:marginal-consistency} characterizes the population optimum under the original survey distribution. The rebalanced student variant uses replicated records from underrepresented groups to increase their representation during training and provides all candidate activity chains for population-level alignment in every region. The selection procedure operates independently of the generator architecture and selects one complete chain per individual to improve agreement with aggregate survey statistics without modifying the selected chain. This selection is subject to a school-incidence allowance for each demographic group, followed by a repair step that corrects school-activity placement. Each candidate chain is represented by an hourly activity-state sequence, with each hour assigned to the state occupying the greatest number of minutes among home, work, school, other activity, and travel.

The selection objective combines temporal, behavioral, and OD discrepancies to improve agreement between the selected population and the training survey. The temporal and behavioral components follow the realism criterion used in evaluation, while the OD term provides an additional measure of spatial agreement. The selection objective serves as a deployment-time surrogate for the evaluation criterion. It uses the training population rather than the held-out population as the reference, groups candidate chains into segments by their own content rather than respondents by their observed chains, and sums rather than averages the hourly slot divergences. The maximum slot, share, transition, segment, and behavioral terms retain the realism criterion weights, with the OD weight fixed at 4 across regions. The hourly slot term sums divergences over 24 hours, giving it 24 times its averaged evaluation weight. The selection objective measures discrepancies between the selected population and the training survey through a weighted sum of Jensen-Shannon divergences, which is formulated as
\begin{equation}
\begin{split}
J(\mathbf{z})
={}&
\sum_{h=1}^{24} D_{h}^{\mathrm{slot}}(\mathbf{z})
+2\max_{h} D_{h}^{\mathrm{slot}}(\mathbf{z})
+D^{\mathrm{share}}(\mathbf{z})
+1.5\,D^{\mathrm{trans}}(\mathbf{z})
+2\max_{s}\frac{1}{24}\sum_{h=1}^{24} D_{h}^{\mathrm{seg},s}(\mathbf{z})\\
&+
\sum_{q=1}^{17} D^{b_{q}}(\mathbf{z})
+4\,D^{\mathrm{od}}(\mathbf{z}),
\end{split}
\label{eq:selection-objective}
\end{equation}
where $\mathbf{z}$ assigns one candidate chain to each individual, and $J(\mathbf{z})$ denotes the corresponding selection objective. All divergence terms compare the selected activity chains with the training survey. The indices $h$, $s$, and $q$ denote the clock hour, chain segment, and behavioral statistic $b_q$, respectively. The term $D_h^{\mathrm{slot}}(\mathbf{z})$ measures the divergence in hourly activity-state distributions. The terms $D^{\mathrm{share}}(\mathbf{z})$, $D^{\mathrm{trans}}(\mathbf{z})$, and $D_h^{\mathrm{seg},s}(\mathbf{z})$ measure the corresponding divergences in overall activity-state shares, adjacent-hour transitions, and hourly state distributions within segment $s$. The term $D^{b_q}(\mathbf{z})$ measures the divergence in the $q$th of the seventeen behavioral statistics, while $D^{\mathrm{od}}(\mathbf{z})$ measures the divergence in trip OD distributions.

\section{Experimental Design}\label{sec:experimental-study}
This section describes the four HTS datasets and their preprocessing, three student configurations and six baseline methods, the population-level alignment procedure, and the evaluation metrics.

\subsection{Data Description and Preprocessing}\label{sec:exp-data}
\begin{figure}[pos=t, width=0.99\textwidth]
\centering
\includegraphics[width=0.99\linewidth]{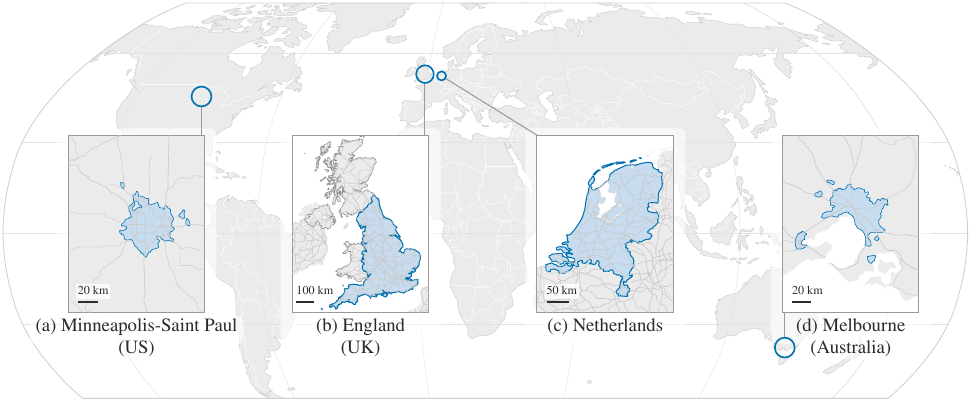}
\caption{Four study regions.}
\label{fig:region}
\end{figure}

Fig.~\ref{fig:region} presents the four study regions used to evaluate the proposed framework: Minneapolis-Saint Paul in the United States (US), England in the United Kingdom (UK), the Netherlands, and Melbourne in Australia. The ordered trip records from these surveys are converted into complete and home-anchored activity chains according to Definitions~\ref{def:chain} and \ref{def:valid}. Chains with fewer than three activities are excluded because they do not represent a meaningful daily activity sequence.
The Minneapolis-Saint Paul data are obtained from the 2023 Metropolitan
Council Travel Behavior Inventory (MCTBI)~\citep{mctbi2023}. The processed sample contains 19{,}074 person-day chains from 5{,}826 respondents across 54 Public Use Microdata Areas (PUMAs). The 2023 National Travel Survey (NTS) of private households in England \citep{nts2024} provides 58{,}763 processed activity chains. The Netherlands data contain 45{,}568 activity chains from the 2023 Onderweg in Nederland (ODiN) survey \citep{odin2023}. The Melbourne data are obtained from the 2023-24
Victorian Integrated Survey of Travel and Activity
(VISTA)~\citep{vista2024} and contain 5{,}546 chains across 48 Local
Government Areas (LGAs). Demographic attributes are obtained directly from the corresponding survey for Minneapolis-Saint Paul, England, the Netherlands, and Melbourne. Gender and age correspond to the reported categories. Employment indicates labor-force status, and study indicates current student enrollment. Education denotes the highest completed qualification, occupation denotes the reported job category, and home zone denotes the residential spatial unit. Table~\ref{tab:data} summarizes the datasets and demographic attributes. The dataset for each of the four study regions is split at the respondent level, with approximately 85\% of the activity chains used for model development and the remaining 15\% for held-out evaluation. The teacher generates personas and rationales for all processed days, but the teacher-generated outputs for the held-out test set are used only in the teacher-informed persona-swap experiment.

\begin{table}[pos=t, width=0.99\textwidth]
\caption{Dataset characteristics and demographic inputs across regions.}
\label{tab:data}
\centering
\footnotesize
\setlength{\tabcolsep}{4pt}\renewcommand{\arraystretch}{1.05}
\newcommand{\yes}{\ensuremath{\checkmark}}   
\newcommand{\no}{\text{-}}

\begin{tabular*}{\linewidth}{@{\extracolsep{\fill}}llcrrrcc@{}}
\toprule
Dataset & Survey & \makecell{Spatial\\resolution} & \makecell{Processed\\chains} & \makecell{Rationalized\\pairs} & \makecell{Held-out\\test} & \makecell{Held-out mean\\chain length} & \makecell{Held-out three-\\activity share (\%)} \\
\midrule
\makecell[l]{Minneapolis-\\Saint Paul} & MCTBI 2023   & PUMA (54)         & 19{,}074 & 19{,}074 & 2{,}785 & 5.679 & 27.0 \\
England & NTS 2023 & Region (9)         & 58{,}763 & 58{,}763 & 8{,}296 & 3.975 & 59.8 \\
Netherlands & ODiN 2023    & Municipality (344) & 45{,}568 & 45{,}568 & 6{,}490 & 4.644 & 35.4 \\
Melbourne & VISTA 2023-24 & LGA (48)         & 5{,}546  & 5{,}546  & 790     & 5.323 & 35.1 \\
\bottomrule
\end{tabular*}

\vspace{0.6em}

\begin{tabular*}{\linewidth}{@{\extracolsep{\fill}}lcccccccc@{}}
\toprule
& \multicolumn{8}{c}{Demographic inputs} \\
\cmidrule(l){2-9}
Dataset & Gender & Age & \makecell{Employment} & Study & \makecell{Driving license} & \makecell{Education} & \makecell{Occupation} & \makecell{Home zone} \\
\midrule
Minneapolis-Saint Paul & \yes & \yes & \yes & \yes & \no  & \yes & \no & \no  \\
England & \yes & \yes & \yes & \no  & \yes & \no  & \no & \yes \\
Netherlands & \yes & \yes & \yes & \yes & \yes & \yes & \no & \no  \\
Melbourne & \yes & \yes & \yes & \yes & \yes & \no  & \yes & \no \\
\bottomrule
\end{tabular*}
\end{table}

\subsection{Experimental Setup}
\label{sec:exp-comparison}\label{sec:exp-analysis}

The three student configurations share the same training procedure and teacher-generated records but differ in their target sequences. The persona-rationale student ($\pi_{\mathrm{PR}}$) targets the persona, rationale, and observed activity chain; the rationale-only student ($\pi_{\mathrm{R}}$) excludes the persona; and the chain-only student ($\pi_{\mathrm{C}}$) retains only the observed activity chain. Two additional controls examine the contributions of the explanatory components. The shuffled-rationale control retains the persona-rationale target structure but jointly permutes personas and rationales across training days within gender, age-bracket, and employment strata, excluding records from the same respondent. This preserves the format and demographic plausibility of the explanations while disrupting their correspondence with the observed activity chains. The persona-only control retains the persona and observed activity chain without the rationale. Both controls follow the persona-rationale training and decoding settings and are evaluated on held-out respondents.
Table~\ref{tab:variants} summarizes the student configurations in terms of their generated components and population-level alignment steps. 

\begin{table}[pos=t, width=0.99\textwidth]
\centering
\providecommand{\yes}{}\providecommand{\no}{}%
\renewcommand{\yes}{\ensuremath{\checkmark}}\renewcommand{\no}{\text{-}}%
\caption{{Student configurations and their components.}}
\label{tab:variants}
\footnotesize
\setlength{\tabcolsep}{4pt}\renewcommand{\arraystretch}{1.05}
\begin{tabular*}{\linewidth}{@{\extracolsep{\fill}}>{\raggedright\arraybackslash}p{0.34\linewidth}cccccc@{}}
\toprule
 & & \multicolumn{3}{c}{Generated components} & \multicolumn{2}{c}{Alignment} \\
\cmidrule(lr){3-5}\cmidrule(lr){6-7}
Configuration & Symbol & Persona & Rationale & Chain & Rebalancing & \begin{tabular}[b]{@{}c@{}}Selection\\and repair\end{tabular} \\
\midrule
Chain & $\pi_{\mathrm{C}}$ & \no & \no & \yes & \no & \yes \\
Rationale $+$ chain & $\pi_{\mathrm{R}}$ & \no & \yes & \yes & \no & \yes \\
Persona $+$ rationale $+$ chain & $\pi_{\mathrm{PR}}$ & \yes & \yes & \yes & \no & \yes \\
Persona $+$ chain & \no & \yes & \no & \yes & \no & \yes \\
Shuffled persona $+$ rationale $+$ chain & \no & Permuted & Permuted & \yes & \no & \yes \\
PaRD-Act & \no & \yes & \yes & \yes & \yes & \yes \\
\bottomrule
\end{tabular*}
\end{table}

The Qwen3.5-27B teacher \citep{qwen2026qwen35} uses 4-bit NF4 quantization, with inference temperature 0.7 and batch size 32. The teacher prompt requires standalone persona profiles and rationales that explain observed activities rather than narrate them. The Qwen3.5-2B student is fine-tuned using QLoRA on a 4-bit-quantized base, with rank 32, scaling $\alpha=64$, dropout $0.05$, and adapters on all linear projections. Training uses two epochs, learning rate $1\times10^{-4}$, cosine scheduling, and effective batch size 32. Student decoding uses temperature $0.8$ and batch size 64 to support diversity in generated activity chains.

The proposed framework is compared with six baseline methods, which cover statistical, deep generative, and activity-based approaches. All baselines use the available demographic attributes, and fitted components share the regional training data.
\begin{itemize}[leftmargin=2.6em,labelwidth=2.2em,labelsep=0.4em,align=left,itemsep=1pt,topsep=4pt]
\item[\textbf{BL1}] \textbf{(Marginal)} generates activity chains through demographic-conditioned marginal sampling.
\item[\textbf{BL2}] \textbf{(IPF)} extends BL1 with origin-conditioned destination sampling from an OD table fitted by IPF \citep{beckman1996ipf}.
\item[\textbf{BL3}] \textbf{(Markov)} uses time-varying first-order activity transitions \citep{wang2024tvmc}.
\item[\textbf{BL4}] \textbf{(RNN)} uses an in-house recurrent activity-chain generator conditioned on demographic attributes and time of day \citep{koushik2023schedule,liao2024deepactivity}.
\item[\textbf{BL5}] \textbf{(ABM)} adopts the ActivitySim prototype MTC specification, with CT-RAMP person types and regionally estimated choice models for daily activity patterns, tour frequency, timing, destinations, travel modes, and stops \citep{activitysim2025platform}. The specification excludes household, land-use, network, income, and vehicle-ownership information unavailable in the surveys.
\item[\textbf{BL6}] \textbf{(ActVAE)} implements the conditional variational autoencoder of \citet{shone2025blackbox} using regional training data and generates activity types and durations.
\end{itemize}

The robustness and sensitivity of the proposed framework are further examined through training data availability, model scale, model family, and persona interventions. Spatial agreement is measured using the log-transformed OD correlation in Eq.~\eqref{eq:logcorr}. The data-scale analysis trains the persona-rationale student on nested subsets ranging from 500 chains to the full regional training sets. The student-scale analysis examines models with 0.8, 2, and 4 billion parameters, while the model-family comparison evaluates Llama-3.2-1B-Instruct and Llama-3.2-3B-Instruct under the same training configuration. 

Persona interventions examine changes in generated activity chains under controlled modifications of persona inputs. The persona-rationale student, trained without rebalancing, first generates a persona from each held-out respondent's demographic attributes, and a sentence specifying a behavioral condition is then appended to regenerate the activity chain. The intervention holds student weights, demographic inputs, and decoding settings fixed while varying the persona text. Four interventions target car use, escort activities, discretionary activities (social, eating out, and outdoor leisure), and work participation, while a fifth serves as a control without specifying a behavioral condition (Table~\ref{tab:interv_clauses}).

\begin{table}[pos=t, width=0.99\textwidth]
\centering
\caption{Persona interventions and intended outcome changes.}
\label{tab:interv_clauses}
\footnotesize
\setlength{\tabcolsep}{4pt}\renewcommand{\arraystretch}{1.05}
\begin{tabular*}{\linewidth}{@{\extracolsep{\fill}}lll>{\raggedright\arraybackslash}p{0.27\linewidth}>{\raggedright\arraybackslash}p{0.27\linewidth}@{}}
\toprule
Intervention & Outcome & Direction & Original wording & Paraphrase \\
\midrule
No car & Car-trip share & Decrease & They do not own a car and cannot drive; they rely on the bus, walking, and other non-car modes for every trip. & Without a car or a driving license, they get everywhere by bus, on foot, or by other non-car means. \\
\addlinespace[3pt]
Caregiver & Escort activities & Increase & They are the sole caregiver for two young school-age children and personally handle every school drop-off and pick-up each day. & As the only caregiver of two primary-school children, they take the children to school and collect them every single day. \\
\addlinespace[3pt]
Socializing & Discretionary activities & Increase & They love dining out and evening social gatherings, and do so several times a week. & Eating out and meeting friends in the evening are their favorite pastimes, and they go out several times each week. \\
\addlinespace[3pt]
Work from home & Work activities & Decrease & They now work entirely from home and no longer travel to any workplace. & Their job is now done entirely at home, so they never commute to an office or any other place of work. \\
\addlinespace[3pt]
Control & None & None & They enjoy listening to podcasts and reading novels in their spare time, and have followed the same radio program for many years. & They like listening to podcasts and reading fiction in their free time, and they have kept the same radio habit for years. \\
\bottomrule
\end{tabular*}
\end{table}

The ablation experiments use unweighted training data to distinguish the contributions of persona and rationale representations from population-level alignment. PaRD-Act combines the persona-rationale student, trained on personas, rationales, and observed activity chains, with subsequent population-level alignment. This alignment applies three operations using training statistics and settings fixed before held-out evaluation and reused across regions. First, rebalancing oversamples the training records of student respondents fourfold during student fine-tuning. Second, the rebalanced student generates three candidate activity chains per individual, and greedy coordinate descent selects one candidate to reduce discrepancies in hourly activity distributions, activity shares, nighttime and travel counts, and OD frequencies relative to the training survey. Third, school-activity constraints and propensity-based repair limit implausible school participation based on demographic patterns in the training data. The same candidate selection and school-activity repair procedures are applied to baseline and student generators under their respective candidate-generation protocols.

\subsection{Evaluation Metrics}\label{sec:exp-metrics}
The evaluation metrics are aligned with the comparative and targeted analyses described above. The three student configurations and six baseline methods are assessed using common measures of daily activity-chain realism, population-level behavioral and structural fidelity, and aggregate spatial agreement. Each method generates one activity chain for every test individual. Parse rate denotes the proportion of outputs that conform to the required format. Schema validity denotes the proportion of generated chains that pass schema validation. The primary measure of day-structure realism is the composite evaluation framework proposed in recent mobility-generation research \citep{mobevolve2026}. Each continuous-time chain is converted into a
minute-level activity sequence. Inter-activity intervals are labeled as travel,
while periods before the first activity and after the final activity are
labeled as home. Each hour is then assigned the activity label that occupies the largest number of minutes, with labels drawn from the set
\begin{equation}
\mathcal{A}
=
\{
\textit{Home},
\textit{Work},
\textit{School},
\textit{Others},
\textit{Travel}
\},
\label{eq:activity-set}
\end{equation}
where $\mathcal{A}$ denotes the activity-state set for the hourly representation. This assignment produces a sequence of 24 hourly activity states.

The total realism score combines individual, distributional, and behavioral
components as
\begin{equation}
S_{\mathrm{final}}
=
S_{\mathrm{ind}}
+
S_{\mathrm{dist}}
+
S_{\mathrm{beh}},
\label{eq:battery}
\end{equation}
where $S_{\mathrm{final}}$ denotes the total realism score, and $S_{\mathrm{ind}}$, $S_{\mathrm{dist}}$, and $S_{\mathrm{beh}}$ denote its individual, distributional, and behavioral components, respectively. Lower values indicate closer agreement with the observed activity patterns. The arrow after each metric name in table headers and on figure axes indicates whether lower ($\downarrow$) or higher ($\uparrow$) values are better. The divergence terms use Jensen-Shannon divergence with natural logarithms, consistent with Eq.~\eqref{eq:selection-objective}.

The individual component is
$S_{\mathrm{ind}}=(1-\text{slot accuracy})+(1-\text{weighted F1})$,
where slot accuracy measures hourly agreement between generated and observed activities, and weighted F1 measures classification performance across the five activity categories of Eq.~\eqref{eq:activity-set}. 

The distributional component is
$S_{\mathrm{dist}}
=
D^{\mathrm{slot}}_{\mathrm{mean}}
+
2\,D^{\mathrm{slot}}_{\max}
+
D^{\mathrm{share}}
+
1.5\,D^{\mathrm{trans}}
+
2\,D^{\mathrm{seg}}$.
These terms measure the mean and maximum hourly marginal divergences, overall activity-share divergence, adjacent-hour transition divergence, and maximum segment-level hourly divergence, respectively.

The behavioral component $S_{\mathrm{beh}}$ sums 17 Jensen-Shannon divergences representing population-level and segment-specific activity patterns. For this evaluation, respondents are grouped according to their observed activity chains: employed if their chains contain work, students if their chains contain school but no work, and non-work otherwise. Eight population-level terms characterize the first and final activities, nighttime non-home activity, work, other activities, travel, the first non-home hour, and adjacent-hour transitions. Nine segment-specific terms measure other-activity, school, travel, contiguous-activity, and transition patterns across the employed, student, and non-work groups.

Beyond the total realism score of Eq.~\eqref{eq:battery}, population-level behavioral and structural fidelity is further assessed through mean chain length, three-activity share, and the total variation (TV) distances between generated and observed distributions of activity start hours and activity types. Aggregate spatial fidelity is assessed through zone-level OD matrices constructed from observed and generated activity chains. Spatial agreement is measured by the log-transformed OD correlation, defined as
\begin{equation}
\rho_{\log}
=
\operatorname{corr}
\left[
\operatorname{vec}\!\left(
\log\left(1+\mathbf{M}^{\mathrm{gen}}\right)
\right),
\operatorname{vec}\!\left(
\log\left(1+\mathbf{M}^{\mathrm{ref}}\right)
\right)
\right],
\label{eq:logcorr}
\end{equation}
where $\rho_{\log}$ denotes the log-transformed OD correlation, and $\mathbf{M}^{\mathrm{gen}}$ and $\mathbf{M}^{\mathrm{ref}}$ denote the generated and reference $Z\times Z$ OD matrices, respectively. The quantity $Z$ denotes the number of zones, $\operatorname{vec}(\cdot)$ vectorizes the matrix entries, and $\operatorname{corr}$ computes their correlation.


\section{Results}\label{sec:experiments}

This section compares the proposed student configurations with the baseline methods and examines the contributions of persona and rationale representations. The analysis then evaluates the components of the realism score, the effects of population-level alignment, and the agreement between generated and observed activity chains. Further experiments examine temporal and spatial fidelity, training data availability, student model scale and family, and persona representations. The analysis concludes with controlled persona interventions to assess the sensitivity of generated activity chains to specified behavioral conditions.

\subsection{Comparative Performance and Population-Level Alignment}
\label{sec:results-main}\label{sec:results-components}

\begin{figure}[pos=t, width=0.99\textwidth]
\centering
\includegraphics[width=0.99\linewidth]{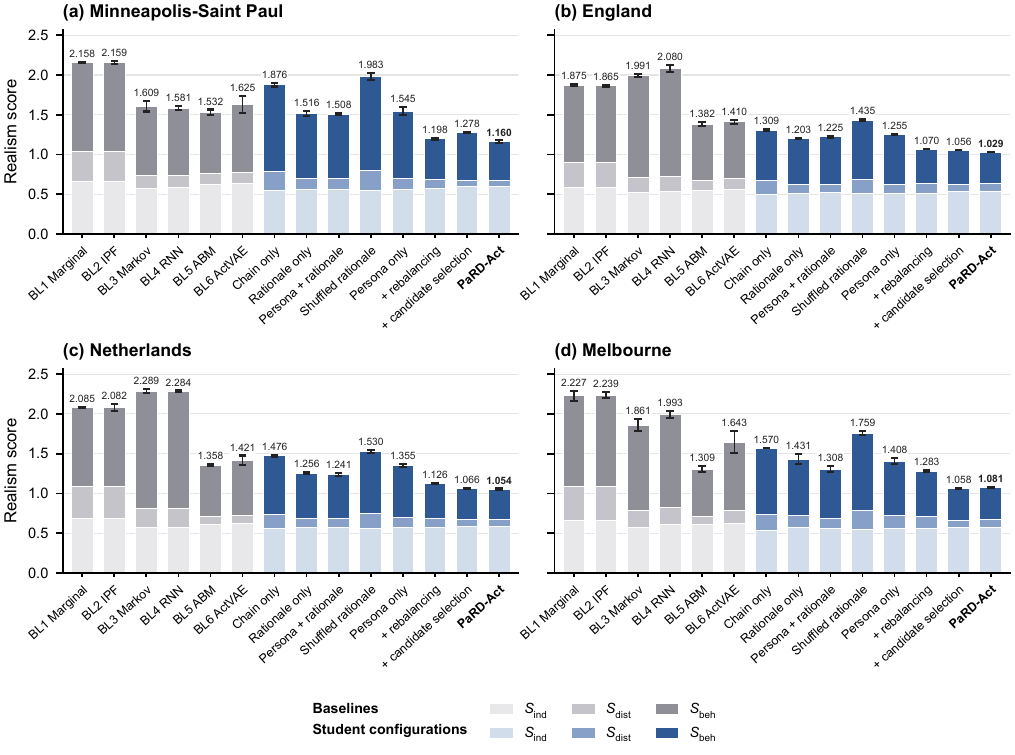}
\caption{Realism scores and components across methods and regions.}
\label{fig:abm}
\end{figure}

Fig.~\ref{fig:abm} compares day-structure realism across the four study regions for the baseline methods, student configurations, and successive population-level alignment stages. Table~\ref{tab:aligned} further compares all generators under the same candidate selection and school-activity repair procedures. The total realism score comprises the individual, distributional, and behavioral components, with lower values indicating closer agreement with observed activity patterns. The stacked bars report component scores, total scores, and standard deviations across three independent repetitions. PaRD-Act in each region is highlighted in bold.

The six baseline methods show regional differences in day-structure realism before population alignment. BL4 achieves the lowest realism score among BL1-BL4 and BL6 in Minneapolis-Saint Paul, while BL6 achieves the lowest score among these methods in England, the Netherlands, and Melbourne. BL5 achieves lower scores than all other baselines across the four regions and serves as the activity-based benchmark for the student comparisons. The comparison between BL5 and the student configurations uses identical demographic inputs and training observations, with one generated activity chain per respondent before population-level alignment. The persona-rationale student achieves lower mean realism scores than BL5 in all four regions, with differences of 0.024, 0.156, 0.117, and 0.001 in Minneapolis-Saint Paul, England, the Netherlands, and Melbourne, respectively. The differences in Minneapolis-Saint Paul and Melbourne are small relative to the variability across repetitions, whereas the improvements in England and the Netherlands are more pronounced. The chain-only student outperforms BL5 only in England, while the rationale-only student achieves lower scores in Minneapolis-Saint Paul, England, and the Netherlands. The persona-rationale student achieves lower scores than the rationale-only student in Minneapolis-Saint Paul, the Netherlands, and Melbourne, while the rationale-only student performs better in England. These results indicate that the full persona-rationale configuration achieves lower realism scores than the activity-based benchmark across all four regions. The persona-rationale student also achieves lower realism scores than both the shuffled-rationale and persona-only controls in all four regions.

The decomposition of the realism score further distinguishes the performance of the persona-rationale student and BL5. Their distributional components differ by no more than 0.026 across the four regions, while the persona-rationale student achieves lower individual-level scores in every region, with differences of 0.031-0.056 relative to standard deviations of at most 0.010 across repetitions. The behavioral component favors the persona-rationale student in England and the Netherlands by 0.107 and 0.080, respectively, but favors BL5 in Minneapolis-Saint Paul and Melbourne by 0.031 and 0.024. Therefore, the individual component consistently favors the persona-rationale student, while the behavioral component strengthens its advantage in England and the Netherlands but partly offsets it in Minneapolis-Saint Paul and Melbourne. 

The comparison with BL5 further reveals differences in behavioral representation. BL5 excludes work activities for retired, homemaker, work-disabled, unemployed, and other non-working categories under its predefined availability rules, although 11.9\% of observed days among these respondents contain work activities in the Netherlands. The persona-rationale student and PaRD-Act both generate work-day shares of 5.6\% for the corresponding held-out respondents, compared with zero for BL5. The persona-rationale student retains its advantage over BL5 after excluding these respondents, with realism score differences of 0.125 in the Netherlands and 0.122 in England. These results indicate that the improvement is not solely attributable to differences in availability constraints. Unlike BL5, which requires predefined person types, availability rules, and choice alternatives, the student learns activity-chain patterns through the same distillation procedure across all four regions.

Table~\ref{tab:main} further examines the contributions of rationale and persona representations to activity-chain generation. The three student configurations share the same unweighted training data and are evaluated before population-level alignment, which allows their effects to be compared under consistent conditions. The chain-level descriptors are evaluated on the same held-out respondents using one generated activity chain per respondent. All configurations achieve parse rates of at least 97.6\% across the four regions. The rationale representation (Rationale $+$ chain) reduces the prevalence of three-activity chains and improves agreement with observed start-hour distributions across all four regions. It also improves the activity-type distribution in three regions, although its effect on mean chain length varies. The additional persona representation (Persona $+$ rationale $+$ chain) further reduces the three-activity share and brings mean chain length closer to observations in every region. Its effects on the start-hour and activity-type distributions are less consistent, with improvements over the rationale-only student in two and three regions, respectively. These results indicate that the intermediate representations improve activity-chain structure, particularly by reducing the prevalence of short chains and bringing mean chain length closer to observations.

\begin{table}[pos=t, width=0.99\textwidth]
\centering
\caption{Persona and rationale ablation at the chain level.}
\label{tab:main}
\footnotesize
\setlength{\tabcolsep}{4pt}
\renewcommand{\arraystretch}{1.05}
\begin{tabular*}{0.9\linewidth}{@{\extracolsep{\fill}}lcccc@{}}
\toprule
Configuration & Minneapolis-Saint Paul & England & Netherlands & Melbourne \\
\midrule
\multicolumn{5}{l}{\emph{Mean chain length}} \\
Chain & 4.695 & 3.412 & 4.080 & 4.454 \\
Rationale $+$ chain & 4.814 & 3.521 & 3.999 & 4.298 \\
Persona $+$ rationale $+$ chain & 4.961 & 3.699 & 4.208 & 4.672 \\
\emph{Observed} & 5.679 & 3.975 & 4.644 & 5.323 \\
\midrule
\multicolumn{5}{l}{\emph{Three-activity share (\%)}} \\
Chain & 43.3 & 81.5 & 50.5 & 56.8 \\
Rationale $+$ chain & 32.7 & 74.2 & 48.0 & 45.0 \\
Persona $+$ rationale $+$ chain & 27.8 & 66.6 & 41.1 & 39.9 \\
\emph{Observed} & 27.0 & 59.8 & 35.4 & 35.1 \\
\midrule
\multicolumn{5}{l}{\emph{Start-hour TV distance} $\downarrow$} \\
Chain & 0.150 & 0.130 & 0.117 & 0.166 \\
Rationale $+$ chain & 0.074 & 0.075 & 0.072 & 0.122 \\
Persona $+$ rationale $+$ chain & 0.076 & 0.062 & 0.056 & 0.128 \\
\midrule
\multicolumn{5}{l}{\emph{Activity-type TV distance} $\downarrow$} \\
Chain & 0.076 & 0.137 & 0.150 & 0.119 \\
Rationale $+$ chain & 0.072 & 0.090 & 0.090 & 0.122 \\
Persona $+$ rationale $+$ chain & 0.081 & 0.062 & 0.067 & 0.106 \\
\bottomrule
\end{tabular*}
\end{table}


Figs.~\ref{fig:cot-example} and \ref{fig:gen-example} illustrate observation-grounded teacher inference and demographic-conditioned student generation. Fig.~\ref{fig:cot-example} shows how the teacher infers a persona and rationale from demographic attributes and an observed activity chain, and the persona describes a mid-career professional who commutes by car. Fig.~\ref{fig:gen-example} shows the student generating a persona, rationale, and activity chain from demographic attributes alone. The examples represent different respondents from the training and held-out datasets who share the same demographic attributes. Both activity chains follow a home-work-shopping-home sequence with car travel, although their zones and times differ. The student-generated persona describes a professional following a conventional work schedule, with a brief shopping stop before returning home. These examples illustrate that the student can generate a plausible persona and rationale alongside an activity chain with a similar structure under the same demographic conditions.

\par\medskip
\noindent\begin{minipage}{0.99\linewidth}
\exbox{inpblueln}{inpblue}{Teacher input: demographics and observed activity chain}{%
Male, age 35-44, employed full-time, not a student, bachelor's degree (Minneapolis-Saint Paul).}\\[3pt]

\exbox{reasongreenln}{reasongreen}{Teacher output: persona and rationale}{%
\emph{Persona.} ``A mid-career professional in a specialized technical field residing in an outer-ring suburb (PUMA 1701) with a commute to a major employment hub in PUMA 1504. He prioritizes efficiency and relies exclusively on his personal vehicle for all mobility due to the low density of his residential zone and the lack of viable transit links to his specific workplace. His routine is rigidly structured around a standard eight-to-five schedule, with a brief, targeted stop at a local retail center before returning home for an early evening.''\\[2pt]
\emph{Rationale.} ``This persona explains the observed chain because his suburban residence in PUMA 1701 necessitates driving to access the job market in PUMA 1504, where public transit is likely insufficient for his specific commute needs. The early departure at 06:47 and late return at 15:34 align with a full-time professional managing a standard workday in a distant employment zone, requiring a long drive. The brief shopping stop in his home PUMA immediately after work reflects a time-constrained individual who consolidates errands into a single, efficient car trip rather than making separate journeys. Finally, the extended stay at home from 15:58 until 03:00 indicates a lifestyle that values a quiet, uninterrupted evening at home, typical of a commuter who has exhausted his daily mobility needs by the time he returns.''}\\[3pt]

\exbox{actionredln}{actionred}{Observed target chain}{%
\texttt{home} (PUMA 1701, 03:00, 208\,min) $\rightarrow$ \texttt{work} (1504, 06:47, 527\,min, car) $\rightarrow$ \texttt{shop\_other} (1701, 15:51, 5\,min, car) $\rightarrow$ \texttt{home} (1701, 15:58, 662\,min, car).}\\[6pt]
\casboxcaption\captionof{figure}{Teacher-generated rationalization example.}
\label{fig:cot-example}
\end{minipage}
\par\medskip

\par\medskip
\noindent\begin{minipage}{0.99\linewidth}
\exbox{inpblueln}{inpblue}{Deployment input: demographics only}{%
Male, age 35-44, employed full-time, not a student, bachelor's degree (Minneapolis-Saint Paul).}\\[3pt]

\exbox{reasongreenln}{reasongreen}{Student output: persona and rationale}{%
\emph{Persona.} ``A mid-career professional in the Twin Cities metro area, likely working in a specialized field requiring a bachelor's degree, lives in PUMA 1609 and commutes to a nearby office in PUMA 1608. He values efficiency and convenience, relying exclusively on his personal vehicle for all travel to maintain a rigid schedule. His lifestyle centers on a standard workday with a brief, targeted errand in the adjacent commercial zone before returning home for an early evening routine.''\\[2pt]
\emph{Rationale.} ``This persona explains the observed day because a full-time professional in this demographic typically adheres to a standard 9-to-5 schedule, resulting in the long, uninterrupted block at the workplace in PUMA 1608. The exclusive use of a car for the commute between PUMA 1609 and 1608 reflects a preference for reliability and speed, common among residents in suburban or semi-urban zones where public transit may be less convenient. The short, distinct shopping trip immediately after work suggests a highly efficient individual who consolidates errands into a quick window between leaving work and returning home, rather than spreading them out. The early return to PUMA 1609 for the remainder of the day aligns with a routine that prioritizes a quiet evening at home, consistent with a single-vehicle commuter who manages his own time without the constraints of a shared household schedule.''}\\[3pt]

\exbox{actionredln}{actionred}{Student-generated activity chain}{%
\texttt{home} (PUMA 1609, 03:00, 225\,min) $\rightarrow$ \texttt{work} (1608, 07:15, 540\,min, car) $\rightarrow$ \texttt{shop\_other} (1608, 16:20, 10\,min, car) $\rightarrow$ \texttt{home} (1609, 16:40, 620\,min, car).}\\[6pt]
\casboxcaption\captionof{figure}{Generation example from the distilled student.}
\label{fig:gen-example}
\end{minipage}
\par\medskip


\begin{table}[pos=t, width=0.99\textwidth]
\centering
\caption{Realism scores under the same candidate selection and school-activity repair procedures.}
\label{tab:aligned}
\footnotesize
\setlength{\tabcolsep}{4pt}\renewcommand{\arraystretch}{1.05}
\begin{tabular*}{\linewidth}{@{\extracolsep{\fill}}lcccc@{}}
\toprule
 & \multicolumn{4}{c}{$S_{\mathrm{final}}$ $\downarrow$} \\
\cmidrule(l){2-5}
Generator & Minneapolis-Saint Paul & England & Netherlands & Melbourne \\
\midrule
BL1 (Marginal) & 1.455\pmsd{0.031} & 1.321\pmsd{0.007} & 1.288\pmsd{0.004} & 1.410\pmsd{0.017} \\
BL2 (IPF) & 1.452\pmsd{0.034} & 1.288\pmsd{0.005} & 1.246\pmsd{0.014} & 1.389\pmsd{0.014} \\
BL3 (Markov) & 1.319\pmsd{0.020} & 1.661\pmsd{0.009} & 1.725\pmsd{0.009} & 1.393\pmsd{0.021} \\
BL4 (RNN) & 1.285\pmsd{0.050} & 1.680\pmsd{0.014} & 1.750\pmsd{0.009} & 1.453\pmsd{0.054} \\
BL5 (ABM) & 1.324\pmsd{0.009} & 1.178\pmsd{0.009} & 1.148\pmsd{0.002} & 1.163\pmsd{0.013} \\
BL6 (ActVAE) & 1.337\pmsd{0.012} & 1.274\pmsd{0.011} & 1.142\pmsd{0.009} & 1.272\pmsd{0.033} \\
Chain & 1.424\pmsd{0.029} & 1.142\pmsd{0.013} & 1.183\pmsd{0.007} & 1.187\pmsd{0.023} \\
Rationale $+$ chain & 1.256\pmsd{0.015} & 1.154\pmsd{0.007} & 1.102\pmsd{0.002} & 1.121\pmsd{0.036} \\
Persona $+$ rationale $+$ chain & 1.249\pmsd{0.026} & 1.171\pmsd{0.009} & 1.104\pmsd{0.012} & 1.110\pmsd{0.020} \\
Shuffled persona $+$ rationale $+$ chain & 1.487\pmsd{0.035} & 1.274\pmsd{0.010} & 1.199\pmsd{0.015} & 1.274\pmsd{0.020} \\
Persona $+$ chain & 1.266\pmsd{0.032} & 1.175\pmsd{0.014} & 1.132\pmsd{0.005} & 1.160\pmsd{0.026} \\
PaRD-Act & \textbf{1.160\pmsd{0.017}} & \textbf{1.029\pmsd{0.001}} & \textbf{1.054\pmsd{0.009}} & \textbf{1.081\pmsd{0.006}} \\
\bottomrule
\end{tabular*}
\end{table}

Population-level alignment builds on the persona-rationale student through rebalancing, candidate selection, and school-activity repair to improve aggregate behavioral fidelity. Fig.~\ref{fig:abm} shows that rebalancing reduces the total realism score from 1.508 to 1.198 in Minneapolis-Saint Paul, 1.225 to 1.070 in England, 1.241 to 1.126 in the Netherlands, and 1.308 to 1.283 in Melbourne. Candidate selection further reduces the scores to 1.056 in England, 1.066 in the Netherlands, and 1.058 in Melbourne, but increases the Minneapolis-Saint Paul score to 1.278. School-activity repair, based on participation propensities estimated from training data, produces final scores of 1.160, 1.029, 1.054, and 1.081, respectively, improving realism in three regions but slightly worsening it in Melbourne. Compared with the persona-rationale student, PaRD-Act reduces the behavioral component by 0.177-0.320, while the individual component changes by no more than 0.028. These results indicate that population-level alignment primarily improves agreement with aggregate behavioral patterns, although the contributions of candidate selection and school-activity repair vary across regions.

PaRD-Act achieves total realism scores 17-26\% lower than those of BL5 prior to population-level alignment. Table~\ref{tab:aligned} examines whether this advantage persists when all generators undergo the same candidate selection and school-activity repair. Rebalancing is a training-time step and is applied only to the student. These procedures reduce realism scores for all baselines, but PaRD-Act retains the lowest score in every region, outperforming the strongest aligned baseline by 7-13\%. 

\begin{figure}[pos=t, width=0.99\textwidth]
\centering
\includegraphics[width=0.99\linewidth]{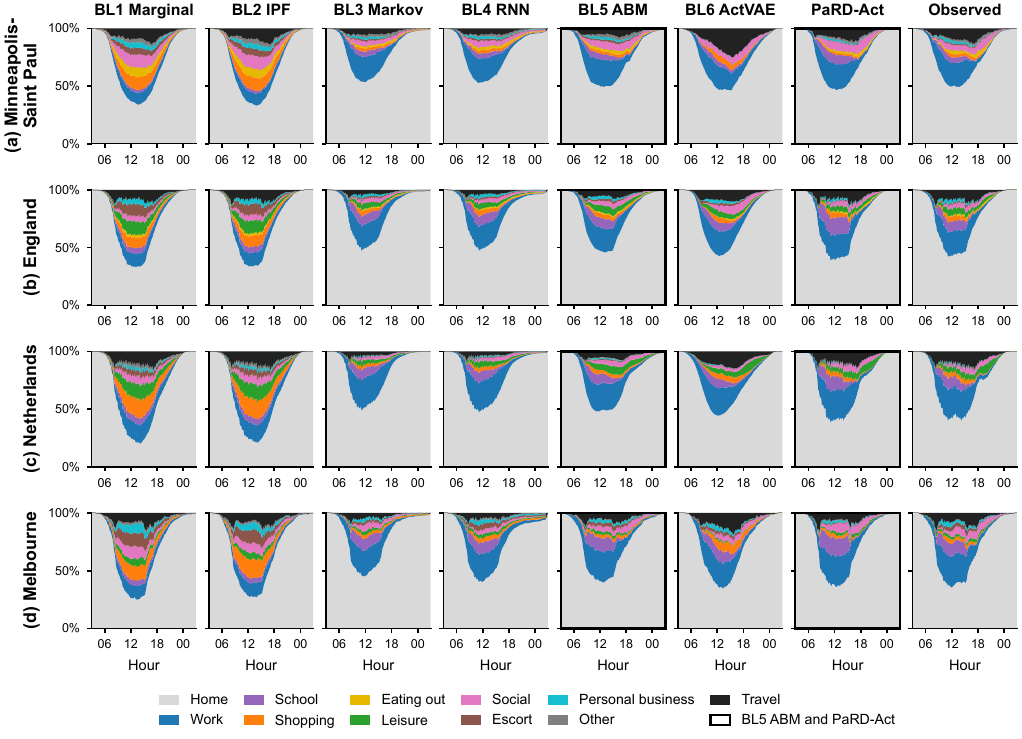}
\caption{Time-of-day activity profiles across methods and regions.}
\label{fig:profiles}
\end{figure}

Fig.~\ref{fig:profiles} compares observed and generated time-of-day activity profiles across the four study regions at ten-minute intervals from 03:00 to 03:00 the following day. The comparison includes the six baseline methods and PaRD-Act. BL1 and BL2 overestimate shopping activities, which account for 15.1-23.9\% of out-of-home activity time compared with 5.8-7.1\% in the observed days. Both methods also overestimate the peak out-of-home share across all four regions. In contrast, BL3 and BL4 concentrate out-of-home activities within a narrower daytime period. Their out-of-home shares at 20:00 range from 4.7\% to 11.7\%, compared with 12.4-22.8\% in the observed days. BL5 more closely reproduces the observed temporal profiles, with peak out-of-home shares of 50.7-60.3\% compared with 50.9-64.6\% observed. Its shopping share also remains close to the observed range, at 5.9-7.1\% compared with 5.8-7.1\%. BL6 produces peak out-of-home shares of 53.8-65.5\% close to the observed range and out-of-home shares at 20:00 of 14.1-22.6\% within the observed range, while shopping shares extend above the observed range at 5.9-15.2\%. The proposed framework similarly reproduces the overall temporal activity patterns across the four regions. PaRD-Act achieves peak out-of-home shares of 53.4-64.3\%, close to the observed range of 50.9-64.6\%. Its out-of-home shares at 20:00 range from 11.3\% to 18.1\%, compared with 12.4-22.8\% observed. The largest remaining discrepancy occurs in the Netherlands, where the evening out-of-home share reaches 18.1\% compared with 22.8\% in the observed days. These results indicate that the proposed framework captures the main temporal structure of daily activities.

\subsection{Temporal and Spatial Fidelity of Generated Activity Chains}
\label{sec:results-chain}

The total realism score summarizes agreement with observed activity patterns across individual, distributional, and behavioral components. This subsection further examines activity-specific start-time distributions and OD patterns where destination geography is available.

\begin{figure}[pos=t, width=0.99\textwidth]
\centering
\includegraphics[width=0.99\linewidth]{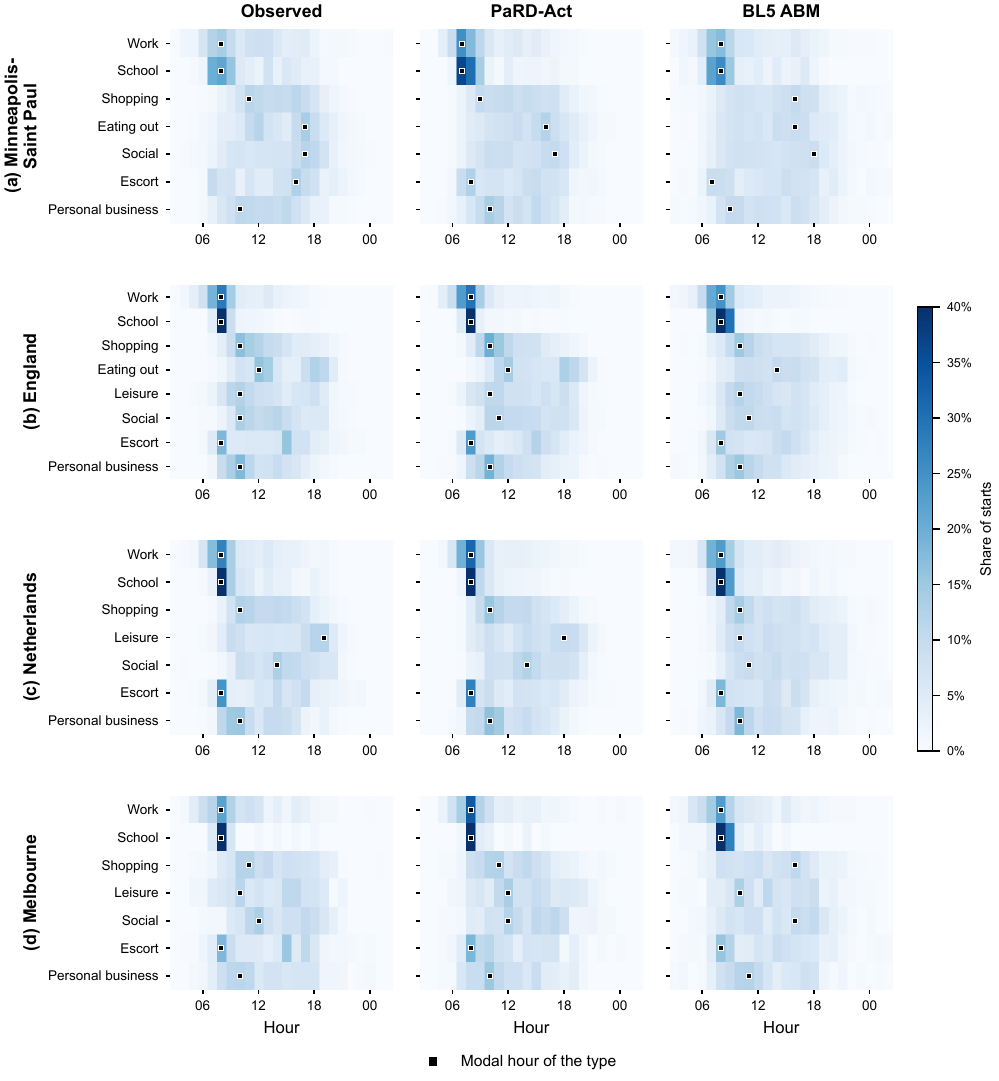}
\caption{Hourly activity start-time distributions by source and region.}
\label{fig:timing}
\end{figure}

Fig.~\ref{fig:timing} compares the hourly start-time distributions of individual activity types for observed days, PaRD-Act, and BL5. The observed distributions exhibit distinct temporal patterns, with work and school concentrated around 08:00, shopping and personal business around 10:00-11:00, and social activities distributed over a broader daytime period. PaRD-Act reproduces these patterns, with modal start times within one hour of observations for 5 of 7 activity types in Minneapolis-Saint Paul, 8 of 8 in England, 7 of 7 in the Netherlands, and 6 of 7 in Melbourne. The average total variation distance across activity types ranges from 0.092 to 0.162. BL5, the strongest baseline by total realism score before population-level alignment, has average distances of 0.148-0.185 across the four regions. PaRD-Act achieves lower distances than BL5 in England, the Netherlands, and Melbourne, while BL5 performs slightly better in Minneapolis-Saint Paul, at 0.150 compared with 0.162. These results indicate that BL5 reproduces activity start-time distributions slightly more closely in Minneapolis-Saint Paul, whereas PaRD-Act performs better in the other three regions.

\begin{figure}[pos=t, width=0.99\textwidth]
\centering
\includegraphics[width=0.99\linewidth]{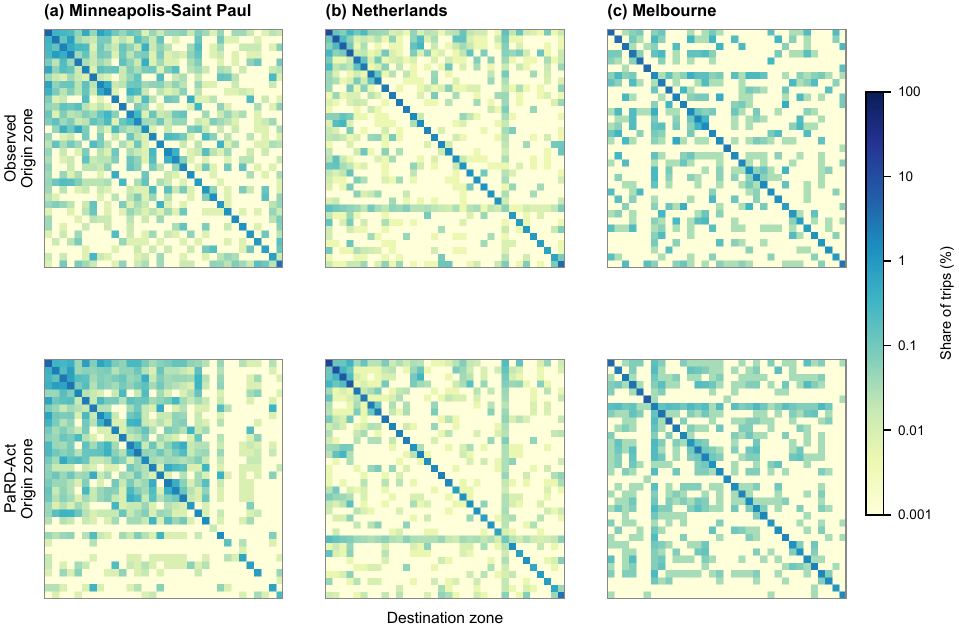}
\caption{Observed and generated OD matrices.}
\label{fig:od}
\end{figure}

Fig.~\ref{fig:od} compares observed OD matrices with those generated by PaRD-Act in Minneapolis-Saint Paul, the Netherlands, and Melbourne. The matrices use the zone definitions available in each survey. Rows and columns denote origin and destination zones ordered by decreasing observed trip ends, with the busiest zones at the top left. The color of each cell shows its share of trips within the matrix as a percentage. The logarithmic color scale is shared across all panels, and within-zone trips lie on the diagonal. The busiest zones that together account for 95\% of observed trip ends in each region are displayed in separate rows and columns, while the remaining zones are merged into one final row and column. The Netherlands matrix is aggregated to 40 COROP (Co\"ordinatiecommissie Regionaal Onderzoeksprogramma) regions and one external zone for display, whereas correlations between log-transformed observed and generated OD flows use the original survey zones. The spatial comparison excludes England because the survey lacks suitable destination geography, and the assignment of all activities to the corresponding home region prevents the evaluation of between-region travel patterns. The OD correlations for Minneapolis-Saint Paul, the Netherlands, and Melbourne are 0.853, 0.742, and 0.832, respectively. The generated matrices reproduce the concentration of trips along the diagonal and several major between-zone flows. These results indicate that PaRD-Act captures broad spatial patterns in regions where destination information is available.

\subsection{Data Efficiency and Model Generalizability}
\label{sec:results-scale}\label{sec:results-modelscale}

\begin{figure}[pos=t, width=0.99\textwidth]
\centering
\includegraphics[width=0.99\linewidth]{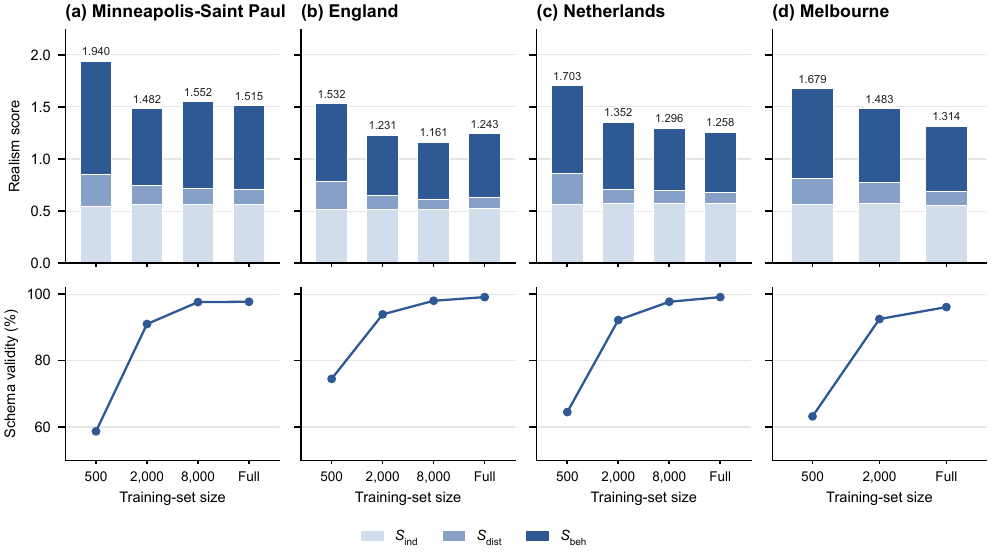}
\caption{Student performance versus training-set size across four regions.}
\label{fig:datascale}
\end{figure}

\begin{figure}[pos=t, width=0.99\textwidth]
\centering
\includegraphics[width=0.99\linewidth]{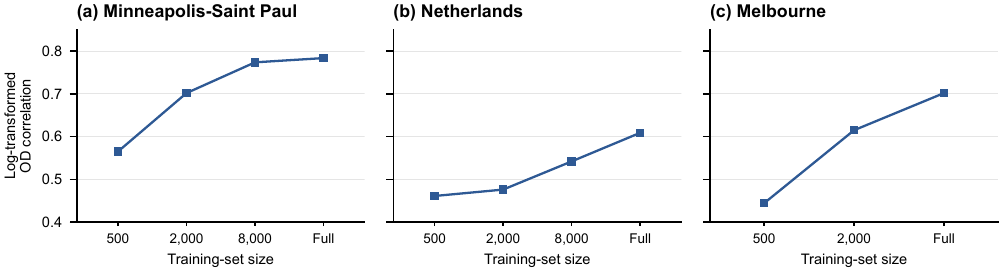}
\caption{Log-transformed OD correlation versus training-set size across three regions.}
\label{fig:datascale_od}
\end{figure}

Figs.~\ref{fig:datascale} and \ref{fig:datascale_od} examine the effect of training-data volume on the persona-rationale student using nested random subsets of the rationalized training data. Schema validity increases with training-set size across all four regions, while the log-transformed OD correlation also improves in the three regions with available destination geography. The total realism score decreases substantially as training volume increases from 500 to 2{,}000 chains, with reductions of 0.196-0.458 across the regions. The score continues to decrease with additional training data in the Netherlands and Melbourne, whereas Minneapolis-Saint Paul and England exhibit non-monotonic changes. The persona-rationale student achieves lower realism scores than BL5 with 2{,}000 training chains in Minneapolis-Saint Paul, England, and the Netherlands. These results indicate that additional rationalized training data consistently improve output validity and spatial agreement, although improvements in day-structure realism depend on the regional dataset.

\begin{table}[pos=t, width=0.99\textwidth]
\centering
\caption{Effect of student model capacity and family.}
\label{tab:modelscale}\label{tab:family}
\footnotesize
\setlength{\tabcolsep}{4pt}\renewcommand{\arraystretch}{1.05}
\begin{tabular*}{\linewidth}{@{\extracolsep{\fill}}lcccccc@{}}
\toprule
Student & Params & $S_{\mathrm{ind}}$ $\downarrow$ & $S_{\mathrm{dist}}$ $\downarrow$ & $S_{\mathrm{beh}}$ $\downarrow$ & $S_{\mathrm{final}}$ $\downarrow$ & Validity (\%) $\uparrow$ \\
\midrule
\multicolumn{7}{l}{\emph{(a) Minneapolis-Saint Paul}} \\
Qwen3.5-0.8B & 0.87B & 0.564\pmsd{0.002} & 0.154\pmsd{0.007} & 0.851\pmsd{0.008} & 1.570\pmsd{0.012} & 98.1 \\
Llama-3.2-1B-Instruct & 1.24B & 0.550\pmsd{0.003} & 0.199\pmsd{0.015} & 0.933\pmsd{0.046} & 1.681\pmsd{0.055} & 89.6 \\
Qwen3.5-2B & 2.27B & 0.567\pmsd{0.001} & 0.139\pmsd{0.003} & 0.802\pmsd{0.012} & 1.508\pmsd{0.015} & 97.3 \\
Llama-3.2-3B-Instruct & 3.21B & 0.560\pmsd{0.005} & 0.148\pmsd{0.003} & 0.787\pmsd{0.018} & 1.494\pmsd{0.024} & 96.0 \\
Qwen3.5-4B & 4.02B & 0.571\pmsd{0.001} & 0.123\pmsd{0.010} & 0.735\pmsd{0.046} & \textbf{1.430\pmsd{0.056}} & 97.2 \\
\midrule
\multicolumn{7}{l}{\emph{(b) England}} \\
Qwen3.5-0.8B & 0.87B & 0.521\pmsd{0.002} & 0.098\pmsd{0.004} & 0.575\pmsd{0.021} & 1.195\pmsd{0.024} & 98.9 \\
Llama-3.2-1B-Instruct & 1.24B & 0.516\pmsd{0.000} & 0.101\pmsd{0.002} & 0.571\pmsd{0.005} & \textbf{1.189\pmsd{0.006}} & 98.1 \\
Qwen3.5-2B & 2.27B & 0.519\pmsd{0.003} & 0.105\pmsd{0.003} & 0.601\pmsd{0.009} & 1.225\pmsd{0.013} & 99.1 \\
Llama-3.2-3B-Instruct & 3.21B & 0.518\pmsd{0.001} & 0.094\pmsd{0.001} & 0.577\pmsd{0.014} & 1.189\pmsd{0.016} & 97.6 \\
Qwen3.5-4B & 4.02B & 0.518\pmsd{0.001} & 0.110\pmsd{0.004} & 0.627\pmsd{0.009} & 1.255\pmsd{0.012} & 99.9 \\
\midrule
\multicolumn{7}{l}{\emph{(c) Netherlands}} \\
Qwen3.5-0.8B & 0.87B & 0.572\pmsd{0.003} & 0.106\pmsd{0.001} & 0.590\pmsd{0.010} & 1.268\pmsd{0.014} & 99.2 \\
Llama-3.2-1B-Instruct & 1.24B & 0.571\pmsd{0.001} & 0.121\pmsd{0.003} & 0.595\pmsd{0.005} & 1.286\pmsd{0.007} & 98.1 \\
Qwen3.5-2B & 2.27B & 0.574\pmsd{0.003} & 0.107\pmsd{0.002} & 0.560\pmsd{0.019} & 1.241\pmsd{0.023} & 99.1 \\
Llama-3.2-3B-Instruct & 3.21B & 0.570\pmsd{0.002} & 0.109\pmsd{0.002} & 0.556\pmsd{0.010} & \textbf{1.235\pmsd{0.011}} & 98.2 \\
Qwen3.5-4B & 4.02B & 0.574\pmsd{0.002} & 0.110\pmsd{0.002} & 0.584\pmsd{0.009} & 1.267\pmsd{0.012} & 99.8 \\
\midrule
\multicolumn{7}{l}{\emph{(d) Melbourne}} \\
Qwen3.5-0.8B & 0.87B & 0.578\pmsd{0.011} & 0.144\pmsd{0.004} & 0.624\pmsd{0.036} & 1.347\pmsd{0.050} & 95.3 \\
Llama-3.2-1B-Instruct & 1.24B & 0.557\pmsd{0.005} & 0.159\pmsd{0.009} & 0.685\pmsd{0.043} & 1.401\pmsd{0.055} & 86.4 \\
Qwen3.5-2B & 2.27B & 0.561\pmsd{0.006} & 0.131\pmsd{0.002} & 0.616\pmsd{0.042} & 1.308\pmsd{0.038} & 95.9 \\
Llama-3.2-3B-Instruct & 3.21B & 0.562\pmsd{0.003} & 0.152\pmsd{0.005} & 0.648\pmsd{0.024} & 1.362\pmsd{0.030} & 97.2 \\
Qwen3.5-4B & 4.02B & 0.554\pmsd{0.012} & 0.125\pmsd{0.001} & 0.592\pmsd{0.057} & \textbf{1.271\pmsd{0.056}} & 97.8 \\
\bottomrule
\end{tabular*}
\end{table}

Table~\ref{tab:modelscale} compares the persona-rationale student retrained in every region using Qwen3.5 models with 0.8, 2, and 4 billion parameters and Llama-3.2-1B-Instruct and Llama-3.2-3B-Instruct at approximately matched capacities. The smaller Llama student exhibits lower schema validity than the corresponding Qwen student in Minneapolis-Saint Paul and Melbourne, while the larger Llama student achieves schema validity rates of 96.0\% and 97.2\%, respectively. The comparison is also influenced by differences in pretraining, tokenization, and model capacity, which limit the attribution of performance differences to model family alone. The Qwen3.5-2B student is retained as the default configuration because it provides competitive realism and schema validity across the four regions with lower computational requirements than the larger models.

\subsection{Effects of Persona Representation}
\label{sec:results-detail}\label{sec:results-swap}

\begin{table}[pos=t, width=0.99\textwidth]
\centering
\caption{Effect of persona detail level.}
\label{tab:detail}
\footnotesize
\setlength{\tabcolsep}{4pt}\renewcommand{\arraystretch}{1.05}
\begin{tabular*}{\linewidth}{@{\extracolsep{\fill}}lcccc@{}}
\toprule
Persona detail & $S_{\mathrm{ind}}$ $\downarrow$ & $S_{\mathrm{dist}}$ $\downarrow$ & $S_{\mathrm{beh}}$ $\downarrow$ & $S_{\mathrm{final}}$ $\downarrow$ \\
\midrule
\multicolumn{5}{l}{\emph{(a) Minneapolis-Saint Paul}} \\
Truncated & 0.557 & 0.184 & 0.916 & 1.657\pmsd{0.034} \\
Generated & 0.567 & 0.139 & 0.802 & 1.508\pmsd{0.015} \\
Own full & 0.572 & 0.147 & 0.833 & 1.553\pmsd{0.027} \\
Enriched & 0.596 & 0.133 & 0.547 & \textbf{1.276\pmsd{0.023}} \\
\midrule
\multicolumn{5}{l}{\emph{(b) England}} \\
Truncated & 0.513 & 0.134 & 0.605 & 1.252\pmsd{0.010} \\
Generated & 0.519 & 0.105 & 0.601 & 1.225\pmsd{0.013} \\
Own full & 0.522 & 0.105 & 0.591 & 1.218\pmsd{0.012} \\
Enriched & 0.539 & 0.089 & 0.536 & \textbf{1.164\pmsd{0.013}} \\
\midrule
\multicolumn{5}{l}{\emph{(c) Netherlands}} \\
Truncated & 0.561 & 0.176 & 0.665 & 1.401\pmsd{0.008} \\
Generated & 0.574 & 0.107 & 0.560 & 1.241\pmsd{0.023} \\
Own full & 0.572 & 0.111 & 0.572 & 1.255\pmsd{0.012} \\
Enriched & 0.604 & 0.109 & 0.500 & \textbf{1.213\pmsd{0.009}} \\
\midrule
\multicolumn{5}{l}{\emph{(d) Melbourne}} \\
Truncated & 0.560 & 0.177 & 0.712 & 1.449\pmsd{0.020} \\
Generated & 0.561 & 0.131 & 0.616 & 1.308\pmsd{0.038} \\
Own full & 0.549 & 0.154 & 0.675 & 1.378\pmsd{0.101} \\
Enriched & 0.549 & 0.124 & 0.561 & \textbf{1.234\pmsd{0.047}} \\
\bottomrule
\end{tabular*}
\end{table}

Table~\ref{tab:detail} compares activity-chain generation under four persona-detail conditions using the same student and held-out respondents within each region. In the generated condition, the student generates a persona, rationale, and activity chain from demographic attributes alone. The truncated condition fixes the first sentence of the persona as a prefix. The own-full condition fixes the complete persona from a single decode as a prefix to eliminate persona variation. The enriched condition extends that persona using the 27B teacher and demographic attributes. Appendix~\ref{app:detail} presents the corresponding persona texts for one respondent per region. The first three conditions operate without teacher assistance at deployment, whereas enrichment requires an additional teacher inference. 

The amount of persona detail affects day-structure realism across all four regions. Truncation increases the total realism score compared with the generated condition by 0.149 in Minneapolis-Saint Paul, 0.027 in England, 0.160 in the Netherlands, and 0.141 in Melbourne. The enriched condition achieves the lowest scores in every region. It reduces the generated condition scores from 1.508 to 1.276 in Minneapolis-Saint Paul, 1.225 to 1.164 in England, 1.241 to 1.213 in the Netherlands, and 1.308 to 1.234 in Melbourne. These improvements are primarily associated with lower behavioral scores, although the individual component does not improve consistently. The smaller gains in England and the Netherlands suggest that the benefits of additional persona detail vary across regions. 

The own-full condition fixes a previously generated persona, whereas the generated condition produces a new persona for each activity chain. Its total realism score differs from that of the generated condition by less than 0.05 in Minneapolis-Saint Paul, England, and the Netherlands, while the difference reaches 0.070 in Melbourne. The direction of the difference also varies across regions. These results indicate that fixing a complete student-generated persona does not consistently improve performance, whereas teacher-assisted enrichment provides additional behavioral context at a higher inference cost.

\begin{table}[pos=t, width=0.99\textwidth]
\centering
\caption{Effect of persona swaps.}
\label{tab:swap}
\footnotesize
\setlength{\tabcolsep}{4pt}\renewcommand{\arraystretch}{1.05}
\begin{tabular*}{\linewidth}{@{\extracolsep{\fill}}lcccc@{}}
\toprule
 & \multicolumn{4}{c}{$S_{\mathrm{final}}$ $\downarrow$} \\
\cmidrule(l){2-5}
Teacher persona from & Minneapolis-Saint Paul & England & Netherlands & Melbourne \\
\midrule
Same respondent & 0.874\pmsd{0.011} & 0.657\pmsd{0.006} & 0.634\pmsd{0.005} & 0.864\pmsd{0.020} \\
Other respondent, same employment status & 1.597\pmsd{0.062} & 1.552\pmsd{0.018} & 1.351\pmsd{0.012} & 1.488\pmsd{0.076} \\
Other respondent, different employment status & 2.391\pmsd{0.024} & 2.661\pmsd{0.030} & 2.342\pmsd{0.026} & 2.521\pmsd{0.112} \\
\bottomrule
\end{tabular*}
\end{table}

The persona-swap experiment further examines how generated activity chains depend on supplied personas across all held-out days in the four regions (Table~\ref{tab:swap}). The experiment replaces the persona supplied to the student while holding demographic attributes fixed. The same-respondent condition uses a teacher-abduced persona derived from the observed day of the same respondent. The remaining two conditions substitute personas from other respondents with either the same or a different employment status. Employment status is selected because it is available in all four surveys and is closely associated with daily activity patterns. The same-respondent condition achieves lower total realism scores than the generated condition in all four regions. In contrast, both swap conditions increase the scores, with larger increases when employment status differs. The deterioration observed under same-employment swaps indicates that persona content influences the realism of generated activity chains beyond the information provided by employment status alone.

\subsection{Sensitivity of Generated Activity Chains to Persona Interventions}
\label{sec:results-intervention}

The detail and swap experiments show that generated activity chains depend on supplied persona content. The persona interventions further examine how generated activity chains respond to behavioral conditions beyond demographic attributes. Predefined availability rules may exclude certain activities even when individuals with the corresponding demographic attributes engage in them. In contrast, persona interventions specify behavioral conditions through natural language without additional variables, predefined rules, or student retraining. Eligible respondents have valid baseline, treatment, and control generations and an initial activity pattern that permits the intended change. The control-adjusted response is calculated as the difference between treatment and control proportions among eligible respondents, reported in percentage points (pp) with paired confidence intervals. This comparison accounts for changes associated with regeneration under a modified persona.

\begin{figure}[pos=t, width=0.99\textwidth]
\centering
\includegraphics[width=0.99\linewidth]{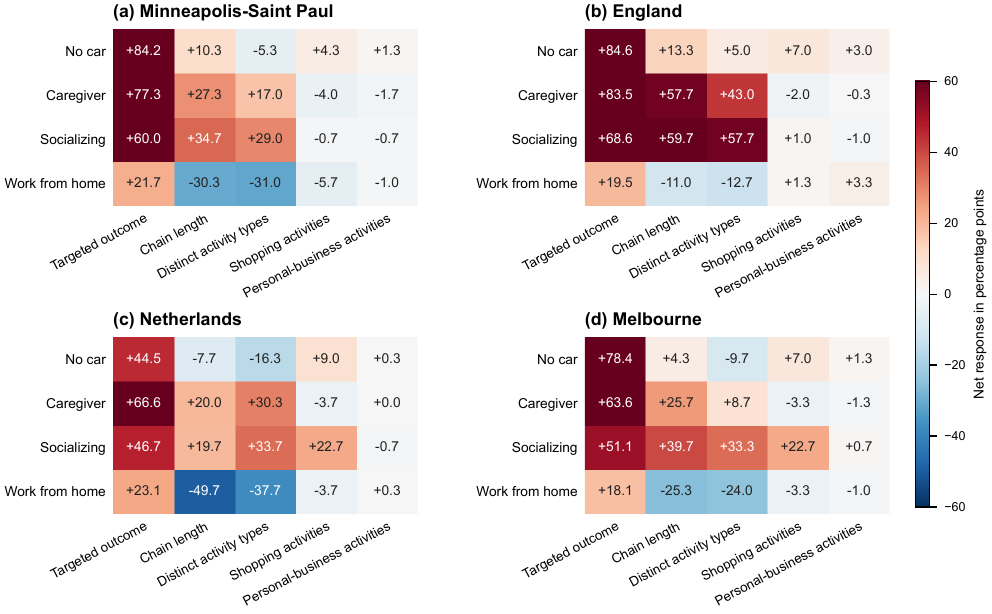}
\caption{Net response to persona edits by outcome.}
\label{fig:intervheat}
\end{figure}

Fig.~\ref{fig:intervheat} presents control-adjusted changes in generated activity chains under the four persona interventions. Each regional panel presents the four persona interventions in Table~\ref{tab:interv_clauses} and five outcomes: the targeted outcome, chain length, number of distinct activity types, shopping activities, and personal-business activities. The first column measures changes in the intended direction, while the remaining columns measure increases in the corresponding outcomes. Cell values indicate the differences between intervention and control shares among eligible respondents in percentage points. Positive values indicate more frequent changes in the intended direction or increases in the corresponding outcomes. The no-car, caregiver, and socializing interventions produce net responses of 44.5-84.6, 63.6-83.5, and 46.7-68.6~pp in the intended direction, respectively. The work-from-home intervention produces smaller responses of 18.1-23.1~pp across the four regions. All control-adjusted responses for the targeted outcome are positive, indicating that the targeted changes exceed those observed under the control condition. Alternative wording of each intervention also produces responses in the intended direction across all four regions. However, the no-car paraphrase reduces net responses by 9.6-50.6~pp in every region, particularly in England and the Netherlands, whereas responses to the other three interventions change by at most 9.7~pp in either direction. The interventions also affect other characteristics of the generated day. Changes in personal-business activities remain between $-2$ and $+3$~pp, while the caregiver and socializing interventions produce larger changes in chain length and the number of distinct activity types. These increases reach 60 and 58~pp, respectively, in England, consistent with the additional activities introduced by the interventions.

\begin{figure}[pos=t, width=0.99\textwidth]
\centering
\includegraphics[width=0.99\linewidth]{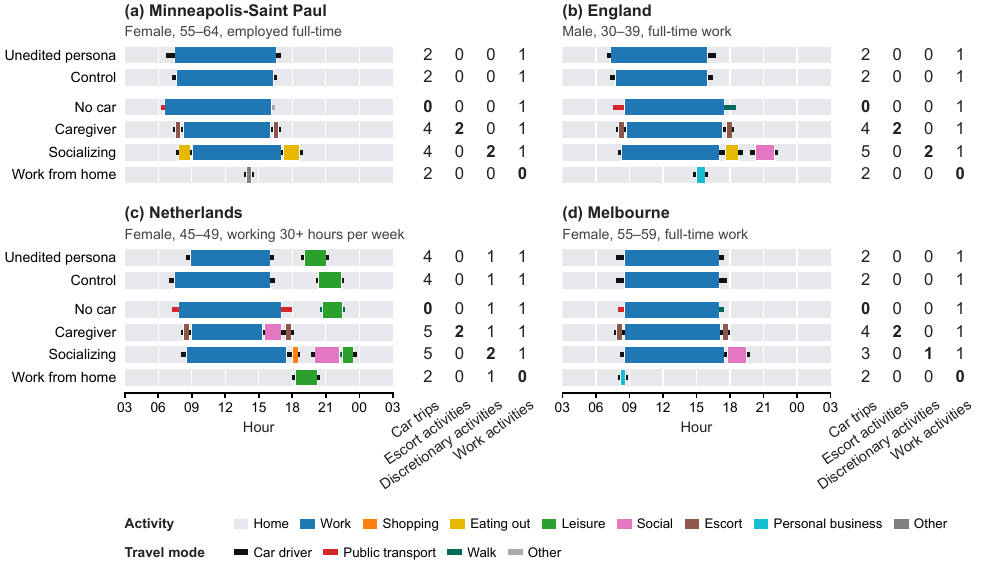}
\caption{Generated days across persona conditions for one respondent per region.}
\label{fig:edits}
\end{figure}

Fig.~\ref{fig:edits} illustrates the effects of persona interventions on individual generated activity chains.
Each panel compares the unedited day with the four treatment conditions and the control condition for one respondent per region.
The examples are selected such that the unedited days contain three to five activities, all four interventions change the targeted outcomes in the intended direction, and the control condition preserves the activity sequence and outcome counts.
The no-car intervention replaces car travel with other modes, the caregiver intervention introduces escort activities before and after work, and the socializing intervention increases discretionary activities.
The work-from-home intervention removes work activities in each example.
These changes in individual schedules illustrate the behavioral responses observed at the population level in Fig.~\ref{fig:intervheat}.
The smaller response to the work-from-home intervention is consistent with the strong association between surveyed employment status and generated work participation.
Under the same intervention on the persona-rationale student, work activities appear in at most 4\% of generated days for respondents recorded as not employed, retired, permanently sick, or in primary schooling, compared with 51-68\% among full-time employed respondents.
These results indicate that persona edits have less influence on activities strongly associated with surveyed demographic attributes, whereas escorting and socializing remain more responsive to additional behavioral conditions.

\begin{table}[pos=t, width=0.99\textwidth]
\centering
\caption{Persona interventions versus attribute changes with observed reference values.}
\label{tab:flip}
\footnotesize
\setlength{\tabcolsep}{4pt}\renewcommand{\arraystretch}{1.05}
\begin{tabular*}{\linewidth}{@{\extracolsep{\fill}}lccc@{}}
\toprule
 & England & Netherlands & Melbourne \\
\midrule
Observed respondents without a license & 645 & 918 & 20 \\
\midrule
\multicolumn{4}{l}{\emph{(a) Car-trip share (\%)}} \\
Control & 85.6 & 56.6 & 86.6 \\
Persona intervention & 20.6 & 10.2 & 11.6 \\
Attribute change & 43.1 & 15.5 & 27.8 \\
\emph{Observed reference} & \emph{35.7} & \emph{20.4} & \emph{48.5} \\
\midrule
\multicolumn{4}{l}{\emph{(b) Absolute error compared with observed reference (pp)} $\downarrow$} \\
Control & 49.9 & 36.2 & 38.1 \\
Persona intervention & 15.1 & 10.2 & 36.9 \\
Attribute change & 7.4 & 5.0 & 20.6 \\
\midrule
\multicolumn{4}{l}{\emph{(c) Mean chain length}} \\
Control & 3.839 & 4.270 & 4.823 \\
Persona intervention & 4.503 & 5.374 & 5.919 \\
Attribute change & 3.343 & 3.959 & 4.357 \\
\emph{Observed reference} & \emph{3.471} & \emph{4.277} & \emph{4.000} \\
\bottomrule
\end{tabular*}
\end{table}

Table~\ref{tab:flip} further examines the no-car response by comparing the persona intervention with a change in driving-license status from holder to non-holder in England, the Netherlands, and Melbourne. The observed car-trip share of respondents without a license, adjusted to the age, gender, and employment composition of license holders, serves as the reference. Both interventions substantially reduce car use, although the attribute change produces smaller absolute errors than the persona intervention (7.4 versus 15.1~pp in England, 5.0 versus 10.2~pp in the Netherlands, and 20.6 versus 36.9~pp in Melbourne) and mean chain lengths closer to observations. However, the two interventions represent different behavioral conditions. The attribute change specifies the absence of a driving license, whereas the persona intervention specifies no car ownership or driving. Respondents without a license may still travel as car passengers, so the observed car-trip share provides a more direct reference for the attribute change. These results indicate that persona interventions complement attribute changes: where a surveyed attribute exists, changing it reproduces observed behavior more closely, whereas a persona edit can express conditions, such as car ownership, that no surveyed attribute represents.

\section{Discussion}\label{sec:discussion}

The results suggest that the rationale and persona serve different roles in activity-chain generation. The rationale provides an intermediate explanation between demographic attributes and daily activities, while the persona offers an explicit representation of behavioral context that can be modified. The persona-detail and persona-swap experiments show that generated schedules respond to the content of this representation, and the intervention experiments demonstrate how specified behavioral conditions influence generated activity participation and travel modes. However, teacher-inferred personas are constructed from observed activity chains rather than independently reported by respondents. They therefore represent plausible explanations rather than verified descriptions of individual behavior. The driving-license comparison further illustrates the distinction between changes to surveyed demographic attributes and persona interventions that specify additional behavioral conditions. Population-level alignment complements persona-based activity-chain generation by improving agreement with aggregate survey patterns across all four regions. These findings highlight the importance of both individual behavioral representation and population-level fidelity in activity-chain generation.

The PaRD-Act framework advances activity-chain generation in both realism and behavioral controllability, which expands the capabilities of activity-based and agent-based transportation models. The compact student supports population-scale generation without repeated teacher inference. The evaluation across four regional surveys demonstrates that the framework can be applied to different demographic schemas and mobility patterns. However, each regional model was trained on its respective survey, and cross-regional transfer remains untested. Future research should explore a region-generalizable mobility world model that learns shared activity-generation patterns across regions and reduces dependence on region-specific survey data.

\section{Conclusion}\label{sec:conclusion}

This study developed PaRD-Act, a survey-grounded framework for generating complete daily activity chains from demographic attributes. The framework introduced natural-language personas to explicitly represent behavioral context beyond structured demographic attributes. A large teacher inferred plausible personas and behavioral rationales from observed survey activity chains, while a compact student learned to generate the personas, rationales, and activity chains from demographic attributes alone. Population-level alignment further refined the generated activity chains to improve agreement with observed activity and travel patterns.

The framework was evaluated using four HTS datasets from Minneapolis-Saint Paul, England, the Netherlands, and Melbourne. The distilled student achieved lower realism scores than the ABM baseline in three regions and matched it in Melbourne. PaRD-Act achieved realism scores 7-13\% lower than those of the strongest aligned baseline in every region. The generated activity chains reproduced temporal activity patterns across all four regions and broad OD patterns in the three regions with available destination information. The ablation experiments demonstrated that rationales improved activity-chain structure, while the content and detail of personas influenced the realism of generated activity chains. Persona interventions further produced directional changes in activity participation and travel modes under specified behavioral conditions. PaRD-Act thus provides a survey-based approach that integrates behavioral conditions beyond structured demographic attributes into activity-chain generation.


\section*{CRediT authorship contribution statement}
\textbf{Guoliang Feng.} Conceptualization, Methodology, Software, Formal analysis,
Visualization, Investigation, Writing - original draft, Writing - review \& editing.
\textbf{Chaewon Yoon.} Data curation, Investigation.
\textbf{Soomin Woo.} Methodology, Validation, Data curation, Funding acquisition, Writing - review
\& editing.
\textbf{Seongjin Choi.} Conceptualization, Methodology, Software, Supervision, Writing - review \& editing.


\section*{Funding}
This study was supported by the National Research Foundation of Korea (NRF) grant funded by the Korea government (MSIT) (RS 2025-00520858).

\section*{Declaration of generative AI use}
During the preparation of this work, the authors used a generative AI coding assistant to support code development, figure editing, and language editing. After using this tool, the authors reviewed and edited the content as needed and take full responsibility for the content of the publication.

\section*{Data and code availability}
The study uses four household travel surveys \citep{mctbi2023,nts2024,odin2023,vista2024}, which are available subject to the access conditions of the respective data providers. The authors do not redistribute the survey microdata. The code will be made publicly available upon publication. The public interactive demo at \url{https://umn-choi-lab.github.io/activity-chains/} shows personas, rationales, and activity chains generated by the student model from synthetic demographic profiles and contains no survey records.

\clearpage
\appendix
\setcounter{table}{0}\renewcommand{\thetable}{A\arabic{table}}
\section{Examples of Persona Representation}\label{app:detail}

The tables present example persona texts for the four conditions of the persona-detail experiment, using one respondent per region from Fig.~\ref{fig:edits}. The generated row shows a persona produced by the student, while the own-full row shows a complete student-generated persona supplied as input for subsequent activity-chain generation. The truncated row contains the first sentence of the own-full persona, and the enriched row shows the own-full persona extended by the teacher based on demographic attributes.
\begin{table}[pos=h, width=0.99\textwidth]
\centering
\caption{Persona texts for the Minneapolis-Saint Paul respondent in Fig.~\ref{fig:edits}.}
\label{tab:app_msp}
\footnotesize
\setlength{\tabcolsep}{4pt}\renewcommand{\arraystretch}{1.05}
\begin{tabular*}{\linewidth}{@{\extracolsep{\fill}}l>{\raggedright\arraybackslash}p{0.78\linewidth}@{}}
\toprule
Condition & Persona text \\
\midrule
Truncated & A dedicated full-time professional in her late 50s, likely a manager or specialist in a local service or administrative role within the Twin Cities metro. \\
\addlinespace[3pt]
Generated & A senior professional in the Twin Cities metro area, likely holding a mid-level executive or specialized administrative role, who balances a demanding full-time career with active family caregiving duties. She resides in a suburban PUMA zone (1608) and relies exclusively on her personal vehicle for all mobility, reflecting a lifestyle where time efficiency and direct control over travel are paramount. Her schedule prioritizes a long workday followed by immediate, localized errands and a dedicated drive to escort a family member, indicating a household with dependents requiring transport. \\
\addlinespace[3pt]
Own full & A dedicated full-time professional in her late 50s, likely a manager or specialist in a local service or administrative role within the Twin Cities metro. She prioritizes a structured, car-dependent routine to maintain control over her work-life balance, residing in a suburban PUMA that necessitates driving to reach her office in the adjacent commercial zone. Her lifestyle reflects a preference for efficiency and independence, avoiding public transit to ensure punctuality and seamless transitions between her home and workplace. \\
\addlinespace[3pt]
Enriched & As a dedicated full-time professional in her late fifties, she maintains a highly structured daily rhythm that prioritizes efficiency and independence above all else. Her morning routine begins with a precise schedule, ensuring she is ready to depart her suburban residence well before peak traffic hours, as her reliance on a personal vehicle is non-negotiable for navigating the Twin Cities metro area. Commuting to her adjacent commercial zone office requires driving, a choice she makes to guarantee punctuality and avoid the unpredictability of public transit systems. At work, she functions as a seasoned manager or specialist, leveraging her bachelor's degree and years of experience to handle administrative or local service responsibilities with a calm, organized demeanor. Her workday follows a rigid timeline, with breaks taken strictly to maintain focus, and she leaves promptly to return home, valuing the seamless transition between her professional and private spheres. Once back in her suburban neighborhood, she assumes a central role in household management, often handling maintenance, finances, or meal planning with the same methodical approach she applies to her career. Her leisure activities are equally planned, typically involving local community events, gardening, or short drives to nearby parks, all of which fit neatly into her established routine. She rarely engages in spontaneous travel, preferring familiar routes and destinations that do not disrupt her carefully curated balance of time and energy. This consistent, car-dependent lifestyle allows her to exert full control over her environment, ensuring that every aspect of her day proceeds with the smooth efficiency she demands. \\
\bottomrule
\end{tabular*}
\end{table}

\begin{table}[pos=b, width=0.99\textwidth]
\centering
\caption{Persona texts for the England respondent in Fig.~\ref{fig:edits}.}
\label{tab:app_england}
\footnotesize
\setlength{\tabcolsep}{4pt}\renewcommand{\arraystretch}{1.05}
\begin{tabular*}{\linewidth}{@{\extracolsep{\fill}}l>{\raggedright\arraybackslash}p{0.78\linewidth}@{}}
\toprule
Condition & Persona text \\
\midrule
Truncated & A mid-career professional in the East of England, likely working in logistics, manufacturing, or regional management, who relies entirely on a private vehicle for all mobility. \\
\addlinespace[3pt]
Generated & A 35-year-old shift worker in the East of England, likely employed in logistics or healthcare, who relies on his car for essential errands. He balances a demanding night shift with a compressed daytime routine, prioritizing rest and quick, local shopping trips to maintain household needs. His lifestyle is defined by irregular hours, car dependency, and a strong preference for staying within his immediate region to minimize travel stress. \\
\addlinespace[3pt]
Own full & A mid-career professional in the East of England, likely working in logistics, manufacturing, or regional management, who relies entirely on a private vehicle for all mobility. He lives in a suburban or semi-rural setting where public transport is sparse, necessitating a full car license and daily driving. His lifestyle is strictly routine-bound, with no evening social commitments or secondary activities, prioritizing a direct commute and a solitary return home. \\
\addlinespace[3pt]
Enriched & This mid-career professional in the East of England maintains a highly structured and solitary existence centered around his full-time employment in logistics or regional management. His daily schedule is rigidly defined by the necessity of driving his private vehicle, as the sparse public transport options in his suburban or semi-rural community make a car license an absolute requirement rather than a convenience. He adheres to a strict routine that begins early with a direct commute to work, where he focuses entirely on his professional duties without deviation. Upon finishing his shift, he returns home immediately, eschewing any evening social engagements, secondary hobbies, or spontaneous outings that might disrupt his predictable pattern. His travel habits are exclusively automotive, involving long stretches of driving on regional roads to connect his isolated residence with his workplace, reinforcing his reliance on the automobile for all mobility. At home, he assumes a quiet domestic role, spending his leisure time in solitude through activities that do not require leaving his property or interacting with others. This lifestyle is characterized by a deep commitment to efficiency and routine, where every action is calculated to minimize external variables and maximize the stability of his daily cycle. He finds comfort in the predictability of his life, avoiding the unpredictability of social calendars or complex travel arrangements, ensuring that his world remains manageable and strictly controlled within the bounds of his car and his home. \\
\bottomrule
\end{tabular*}
\end{table}

\begin{table}[pos=b, width=0.99\textwidth]
\centering
\caption{Persona texts for the Netherlands respondent in Fig.~\ref{fig:edits}.}
\label{tab:app_netherlands}
\footnotesize
\setlength{\tabcolsep}{4pt}\renewcommand{\arraystretch}{1.05}
\begin{tabular*}{\linewidth}{@{\extracolsep{\fill}}l>{\raggedright\arraybackslash}p{0.78\linewidth}@{}}
\toprule
Condition & Persona text \\
\midrule
Truncated & This respondent is a highly educated professional in Veenendaal who commutes daily to a specialized role in the rural Hoeksche Waard. \\
\addlinespace[3pt]
Generated & A mid-career professional in Utrecht who prioritizes work-life balance and active mobility, commuting from a suburban household in Nieuwegein. She values efficiency and health, utilizing her car license for flexibility while relying on cycling for daily urban travel. Her schedule reflects a demanding full-time job with a fixed start time, followed by a dedicated evening routine focused on local social engagement and leisure within her immediate municipality. \\
\addlinespace[3pt]
Own full & This respondent is a highly educated professional in Veenendaal who commutes daily to a specialized role in the rural Hoeksche Waard. As a car-dependent worker living in a municipality with limited public transport, she prioritizes a structured work-life balance, utilizing her vehicle for efficient inter-municipal travel and evening social engagement. Her lifestyle reflects a pragmatic approach to mobility, balancing professional obligations with deliberate leisure time in nearby coastal communities. \\
\addlinespace[3pt]
Enriched & As a highly educated professional in her late forties residing in Veenendaal, she maintains a demanding schedule working over thirty hours weekly in a specialized role located in the rural Hoeksche Waard. Her day is governed by a rigid structure necessitated by the significant commute between her home municipality and the workplace, a journey she undertakes exclusively by car given the limited public transport options available in her area. Holding a valid driver's license is essential for her daily life, as she relies entirely on her vehicle to navigate the inter-municipal distance efficiently, ensuring she arrives punctually for work and returns home in time to manage her household responsibilities. Her approach to mobility is deeply pragmatic, treating the car not merely as a tool for work but as the primary enabler for her evening social engagements and deliberate leisure activities. After her professional duties conclude, she often drives to nearby coastal communities to unwind, seeking out environments that offer a distinct contrast to her rural workplace and suburban home. This routine reflects a careful balancing act where every trip is planned with purpose, allowing her to fulfill her career obligations while still carving out quality time for personal enjoyment and social interaction. Her lifestyle is defined by this seamless integration of structured work, efficient travel, and intentional relaxation, all facilitated by her independence on the road. \\
\bottomrule
\end{tabular*}
\end{table}

\begin{table}[pos=b, width=0.99\textwidth]
\centering
\caption{Persona texts for the Melbourne respondent in Fig.~\ref{fig:edits}.}
\label{tab:app_melbourne}
\footnotesize
\setlength{\tabcolsep}{4pt}\renewcommand{\arraystretch}{1.05}
\begin{tabular*}{\linewidth}{@{\extracolsep{\fill}}l>{\raggedright\arraybackslash}p{0.78\linewidth}@{}}
\toprule
Condition & Persona text \\
\midrule
Truncated & A senior professional woman in her late fifties residing in the coastal suburbs of Bayside, who works full-time in the CBD as a specialist consultant. \\
\addlinespace[3pt]
Generated & A seasoned professional in her late fifties residing in the semi-rural Yarra Ranges, she operates as a self-sufficient car driver for her full-time career while managing a demanding household schedule. Her lifestyle prioritizes local self-reliance, utilizing her vehicle to maintain a strict separation between her work obligations and domestic responsibilities. She values the autonomy of driving over public transport, ensuring she can efficiently coordinate her long commute and evening duties within the surrounding regional catchment. \\
\addlinespace[3pt]
Own full & A senior professional woman in her late fifties residing in the coastal suburbs of Bayside, who works full-time in the CBD as a specialist consultant. She values efficiency and autonomy, relying exclusively on her private vehicle to navigate the distance between her home and workplace, avoiding public transport schedules. Her lifestyle is structured around a long, uninterrupted workday, reflecting a career that prioritizes professional focus over social or domestic interruptions during working hours. \\
\addlinespace[3pt]
Enriched & As a senior specialist consultant in her late fifties living in the coastal suburbs of Bayside, she maintains a highly disciplined and autonomous lifestyle centered on professional excellence. Her daily routine is characterized by a rigid structure that prioritizes efficiency, beginning with an early morning departure from home to drive her private vehicle directly to the central business district, a journey she undertakes exclusively to avoid the unpredictability of public transport schedules. Once at the office, she dedicates long, uninterrupted hours to complex consulting projects, deliberately minimizing social interactions or domestic distractions to ensure maximum productivity and focus. Her work arrangement demands a clear separation between professional duties and personal time, leading to a late return home where she assumes a solitary household role, managing her domestic affairs with the same methodical precision she applies to her career. Travel habits remain consistent, with her fully licensed private car serving as her sole mode of transport for all long-distance commutes and occasional regional trips, allowing her to dictate her own itinerary without external constraints. Leisure activities are carefully scheduled around her demanding work hours, often involving solitary pursuits such as reading or gardening that can be enjoyed at her own pace, reinforcing her preference for independence and a controlled environment. This lifestyle reflects a deliberate choice to balance a high-level career with a private life that remains free from the unpredictability of shared schedules or public systems. \\
\bottomrule
\end{tabular*}
\end{table}

\clearpage

\bibliographystyle{cas-model2-names}
\bibliography{refs}

@article{bowmanBenAkiva2001,
  author  = {Bowman, John L. and Ben-Akiva, Moshe E.},
  title   = {Activity-based disaggregate travel demand model system with activity schedules},
  journal = {Transportation Research Part A: Policy and Practice},
  year    = {2001},
  volume  = {35},
  number  = {1},
  pages   = {1--28},
  doi     = {10.1016/S0965-8564(99)00043-9}
}

@incollection{ben2007activity,
  author    = {Ben-Akiva, Moshe E. and Bowman, John L.},
  title     = {Activity Based Travel Demand Model Systems},
  booktitle = {Equilibrium and Advanced Transportation Modelling},
  editor    = {Marcotte, Patrice and Nguyen, Sang},
  publisher = {Springer},
  address   = {Boston, MA},
  year      = {1998},
  pages     = {27--46},
  doi       = {10.1007/978-1-4615-5757-9_2}
}

@inproceedings{deepcam2025,
  title={Next-generation travel demand modeling with a generative framework for household activity coordination},
  author={Liao, Xishun and Ma, Haoxuan and Liu, Yifan and Wei, Yuxiang and He, Brian Yueshuai and Stanford, Chris and Ma, Jiaqi},
  booktitle={2025 IEEE 28th International Conference on Intelligent Transportation Systems (ITSC)},
  pages={561--568},
  year={2025},
  organization={IEEE}
}

@misc{mobevolve2026,
  title        = {{MobEvolve}: An Agentic Self-Evolving Heuristic System for Interpretable Human Mobility Generation},
  author       = {He, Junlin and Tang, Yihong and Nie, Tong and Qu, Ao and Liang, Yuebing and Alizadeh, Hamzeh and Liu, Bang and Ma, Wei and Sun, Lijun},
  year         = {2026},
  eprint       = {2606.01640},
  archivePrefix= {arXiv},
  primaryClass = {cs.AI},
  url          = {https://arxiv.org/abs/2606.01640}
}

@article{beckman1996ipf,
  author  = {Beckman, Richard J. and Baggerly, Keith A. and McKay, Michael D.},
  title   = {Creating synthetic baseline populations},
  journal = {Transportation Research Part A: Policy and Practice},
  year    = {1996},
  volume  = {30},
  number  = {6},
  pages   = {415--429},
  doi     = {10.1016/0965-8564(96)00004-3}
}

@article{sun2015bayesnet,
  author  = {Sun, Lijun and Erath, Alexander},
  title   = {A {B}ayesian network approach for population synthesis},
  journal = {Transportation Research Part C: Emerging Technologies},
  year    = {2015},
  volume  = {61},
  pages   = {49--62},
  doi     = {10.1016/j.trc.2015.10.010}
}

@article{liao2024deepactivity,
  title={Deep Activity Model: A Generative Deep Learning Approach for Human Mobility Pattern Synthesis},
  author={Liao, Xishun and Jiang, Qinhua and He, Brian Yueshuai and Liu, Yifan and Kuai, Chenchen and Ma, Jiaqi},
  journal={IEEE Transactions on Intelligent Transportation Systems},
  year={2026},
  publisher={IEEE}
}

@article{wang2024tvmc,
  author  = {Wang, Weiying and Osaragi, Toshihiro},
  title   = {Generating and understanding human daily activity sequences using Time-Varying {M}arkov Chain models},
  journal = {Travel Behaviour and Society},
  year    = {2024},
  volume  = {34},
  pages   = {100711},
  doi     = {10.1016/j.tbs.2023.100711}
}

@misc{amin2025llmdiary,
  author = {Golrokh Amin, Sepehr and Rhoads, Devin and Fakhrmoosavi, Fatemeh and Lownes, Nicholas E. and Ivan, John N.},
  title  = {Generating Individual Travel Diaries Using Large Language Models Informed by Census and Land-Use Data},
  year   = {2025},
  eprint = {2509.09710},
  archivePrefix = {arXiv},
  primaryClass  = {cs.LG},
  url    = {https://arxiv.org/abs/2509.09710}
}

@inproceedings{aher2023using,
  author    = {Aher, Gati V. and Arriaga, Rosa I. and Kalai, Adam Tauman},
  title     = {Using large language models to simulate multiple humans and replicate human subject studies},
  booktitle = {Proceedings of the 40th International Conference on Machine Learning ({ICML} 2023)},
  series    = {Proceedings of Machine Learning Research},
  volume    = {202},
  publisher = {PMLR},
  year      = {2023},
  pages     = {337--371},
  url       = {https://proceedings.mlr.press/v202/aher23a.html}
}

@article{argyle2023out,
  author  = {Argyle, Lisa P. and Busby, Ethan C. and Fulda, Nancy and Gubler, Joshua R. and Rytting, Christopher and Wingate, David},
  title   = {Out of one, many: Using language models to simulate human samples},
  journal = {Political Analysis},
  year    = {2023},
  volume  = {31},
  number  = {3},
  pages   = {337--351},
  doi     = {10.1017/pan.2023.2}
}

@misc{mobagent2024,
  author = {Li, Xuchuan and Huang, Fei and Lv, Jianrong and Xiao, Zhixiong and Li, Guolong and Yue, Yang},
  title  = {Be More Real: Travel Diary Generation Using {LLM} Agents and Individual Profiles},
  year   = {2024},
  eprint = {2407.18932},
  archivePrefix = {arXiv},
  primaryClass  = {cs.AI},
  url    = {https://arxiv.org/abs/2407.18932}
}

@inproceedings{trajllm2025,
  author    = {Ju, Chenlu and Liu, Jiaxin and Sinha, Shobhit and Xue, Hao and Salim, Flora D.},
  title     = {{TrajLLM}: A Modular {LLM}-Enhanced Agent-Based Framework for Realistic Human Trajectory Simulation},
  booktitle = {Companion Proceedings of the ACM Web Conference 2025 ({WWW} 2025, Demo)},
  year      = {2025},
  eprint    = {2502.18712},
  archivePrefix = {arXiv},
  url       = {https://arxiv.org/abs/2502.18712}
}

@article{mo2026large,
  title={Large language models for travel behavior prediction},
  author={Mo, Baichuan and Xu, Hanyong and Ma, Ruoyun and Cho, Jung-Hoon and Zhuang, Dingyi and Guo, Xiaotong and Zhao, Jinhua},
  journal={Transportation Research Interdisciplinary Perspectives},
  volume={38},
  pages={102124},
  year={2026},
  publisher={Elsevier}
}

@inproceedings{zelikman2022star,
  author    = {Zelikman, Eric and Wu, Yuhuai and Mu, Jesse and Goodman, Noah D.},
  title     = {{STaR}: Bootstrapping Reasoning With Reasoning},
  booktitle = {Advances in Neural Information Processing Systems 35 ({NeurIPS} 2022)},
  year      = {2022},
  eprint    = {2203.14465},
  archivePrefix = {arXiv},
  url       = {https://arxiv.org/abs/2203.14465}
}

@inproceedings{hsieh2023distilling,
  author    = {Hsieh, Cheng-Yu and Li, Chun-Liang and Yeh, Chih-Kuan and Nakhost, Hootan and Fujii, Yasuhisa and Ratner, Alexander and Krishna, Ranjay and Lee, Chen-Yu and Pfister, Tomas},
  title     = {Distilling Step-by-Step! {O}utperforming Larger Language Models with Less Training Data and Smaller Model Sizes},
  booktitle = {Findings of the Association for Computational Linguistics ({ACL} 2023)},
  year      = {2023},
  eprint    = {2305.02301},
  archivePrefix = {arXiv},
  url       = {https://arxiv.org/abs/2305.02301}
}

@inproceedings{li2023scotd,
  author    = {Li, Liunian Harold and Hessel, Jack and Yu, Youngjae and Ren, Xiang and Chang, Kai-Wei and Choi, Yejin},
  title     = {Symbolic Chain-of-Thought Distillation: Small Models Can Also ``Think'' Step-by-Step},
  booktitle = {Proceedings of the 61st Annual Meeting of the Association for Computational Linguistics ({ACL} 2023)},
  year      = {2023},
  eprint    = {2306.14050},
  archivePrefix = {arXiv},
  url       = {https://arxiv.org/abs/2306.14050}
}

@inproceedings{shridhar2022distilling,
  author = {Shridhar, Kumar and Stolfo, Alessandro and Sachan, Mrinmaya},
  title  = {Distilling Reasoning Capabilities into Smaller Language Models},
  booktitle = {Findings of the Association for Computational Linguistics ({ACL} 2023)},
  year   = {2023},
  eprint = {2212.00193},
  archivePrefix = {arXiv},
  url    = {https://arxiv.org/abs/2212.00193}
}

@inproceedings{hu2022lora,
  author    = {Hu, Edward J. and Shen, Yelong and Wallis, Phillip and Allen-Zhu, Zeyuan and Li, Yuanzhi and Wang, Shean and Wang, Lu and Chen, Weizhu},
  title     = {{LoRA}: Low-Rank Adaptation of Large Language Models},
  booktitle = {International Conference on Learning Representations ({ICLR} 2022)},
  year      = {2022},
  eprint    = {2106.09685},
  archivePrefix = {arXiv},
  url       = {https://arxiv.org/abs/2106.09685}
}

@inproceedings{dettmers2023qlora,
  author    = {Dettmers, Tim and Pagnoni, Artidoro and Holtzman, Ari and Zettlemoyer, Luke},
  title     = {{QLoRA}: Efficient Finetuning of Quantized {LLM}s},
  booktitle = {Advances in Neural Information Processing Systems 36 ({NeurIPS} 2023)},
  year      = {2023},
  eprint    = {2305.14314},
  archivePrefix = {arXiv},
  url       = {https://arxiv.org/abs/2305.14314}
}

@article{joubert2020bayesian,
  author  = {Joubert, Johan W. and de Waal, Alta},
  title   = {Activity-based travel demand generation using {Bayesian} networks},
  journal = {Transportation Research Part C: Emerging Technologies},
  volume  = {120},
  pages   = {102804},
  year    = {2020},
  doi     = {10.1016/j.trc.2020.102804},
}

@misc{mctbi2023,
  author = {{Metropolitan Council}},
  title  = {Travel Behavior Inventory ({TBI}) Household Survey},
  year   = {2023},
  howpublished = {\url{https://metrocouncil.org/Transportation/Performance/Travel-Behavior-Inventory.aspx}}
}

@misc{vista2024,
  author = {{Victoria Department of Transport and Planning}},
  title  = {Victorian Integrated Survey of Travel and Activity ({VISTA})},
  year   = {2024},
  howpublished = {\url{https://www.vic.gov.au/victorian-integrated-survey-travel-and-activity}}
}

@misc{odin2023,
  author = {{Statistics Netherlands (CBS) and Rijkswaterstaat}},
  title  = {Onderweg in {Nederland} ({ODiN})},
  year   = {2023},
  howpublished = {\url{https://www.cbs.nl/en-gb/our-services/methods/surveys/brief-survey-description/dutch-national-travel-survey}}
}

@misc{nts2024,
  author = {{UK Department for Transport}},
  title  = {National Travel Survey ({NTS})},
  year   = {2024},
  howpublished = {\url{https://www.gov.uk/government/collections/national-travel-survey-statistics}}
}

@book{horni2016matsim,
  editor    = {Horni, Andreas and Nagel, Kai and Axhausen, Kay W.},
  title     = {The Multi-Agent Transport Simulation {MATSim}},
  publisher = {Ubiquity Press},
  address   = {London},
  year      = {2016},
  isbn      = {978-1-909188-75-4},
  doi       = {10.5334/baw}
}

@article{bradley2010sacsim,
  author  = {Bradley, Mark and Bowman, John L. and Griesenbeck, Bruce},
  title   = {{SACSIM}: An applied activity-based model system with fine-level spatial and temporal resolution},
  journal = {Journal of Choice Modelling},
  volume  = {3},
  number  = {1},
  pages   = {5--31},
  year    = {2010},
  doi     = {10.1016/S1755-5345(13)70027-7}
}

@incollection{vovsha2005activity,
  author    = {Vovsha, Peter and Bradley, Mark and Bowman, John L.},
  title     = {Activity-based travel forecasting models in the {United States}: Progress since 1995 and prospects for the future},
  booktitle = {Progress in Activity-Based Analysis},
  editor    = {Timmermans, Harry},
  publisher = {Elsevier},
  address   = {Amsterdam},
  pages     = {389--414},
  year      = {2005}
}

@inproceedings{davidson2010ctramp,
  author    = {Davidson, William and Vovsha, Peter and Freedman, Joel and Donnelly, Rick},
  title     = {{CT-RAMP} family of activity-based models},
  booktitle = {Proceedings of the 33rd Australasian Transport Research Forum (ATRF)},
  address   = {Canberra, Australia},
  year      = {2010},
  url       = {https://australasiantransportresearchforum.org.au/wp-content/uploads/2022/03/2010_Davidson_Vovsha_Freedman_Donnelly.pdf}
}

@article{miller2003tasha,
  author  = {Miller, Eric J. and Roorda, Matthew J.},
  title   = {Prototype model of household activity-travel scheduling},
  journal = {Transportation Research Record},
  volume  = {1831},
  number  = {1},
  pages   = {114--121},
  year    = {2003},
  doi     = {10.3141/1831-13}
}

@misc{activitysim2025platform,
  author       = {{ActivitySim Consortium}},
  title        = {{ActivitySim}: An open platform for activity-based travel modeling},
  year         = {2025},
  howpublished = {Open-source software, version 1.5.1, \url{https://activitysim.github.io/activitysim/}; source: \url{https://github.com/ActivitySim/activitysim}},
  note         = {Accessed 10 September 2026}
}

@incollection{bhat1999activity,
  author    = {Bhat, Chandra R. and Koppelman, Frank S.},
  title     = {Activity-based modeling of travel demand},
  booktitle = {Handbook of Transportation Science},
  editor    = {Hall, Randolph W.},
  series    = {International Series in Operations Research \& Management Science},
  volume    = {23},
  publisher = {Kluwer Academic Publishers},
  pages     = {35--61},
  year      = {1999},
  doi       = {10.1007/978-1-4615-5203-1_3}
}

@incollection{pinjari2011activity,
  author    = {Pinjari, Abdul Rawoof and Bhat, Chandra R.},
  title     = {Activity-based travel demand analysis},
  booktitle = {A Handbook of Transport Economics},
  editor    = {de Palma, Andr{\'e} and Lindsey, Robin and Quinet, Emile and Vickerman, Roger},
  publisher = {Edward Elgar},
  address   = {Cheltenham, UK},
  chapter   = {10},
  pages     = {213--248},
  year      = {2011},
  doi       = {10.4337/9780857930873.00017}
}

@inproceedings{ye2009ipu,
  author    = {Ye, Xin and Konduri, Karthik C. and Pendyala, Ram M. and Sana, Bhargava and Waddell, Paul},
  title     = {A methodology to match distributions of both household and person attributes in the generation of synthetic populations},
  booktitle = {Transportation Research Board 88th Annual Meeting Compendium of Papers},
  address   = {Washington, DC},
  year      = {2009},
  url       = {https://scag.ca.gov/sites/main/files/file-attachments/populationsynthesizerpaper_trb.pdf}
}

@article{farooq2013simulation,
  author  = {Farooq, Bilal and Bierlaire, Michel and Hurtubia, Ricardo and Fl{\"o}tter{\"o}d, Gunnar},
  title   = {Simulation based population synthesis},
  journal = {Transportation Research Part B: Methodological},
  volume  = {58},
  pages   = {243--263},
  year    = {2013},
  doi     = {10.1016/j.trb.2013.09.012}
}

@inproceedings{santurkar2023whose,
  author    = {Santurkar, Shibani and Durmus, Esin and Ladhak, Faisal and Lee, Cinoo and Liang, Percy and Hashimoto, Tatsunori},
  title     = {Whose opinions do language models reflect?},
  booktitle = {Proceedings of the 40th International Conference on Machine Learning},
  series    = {Proceedings of Machine Learning Research},
  volume    = {202},
  pages     = {29971--30004},
  publisher = {PMLR},
  year      = {2023},
  url       = {https://proceedings.mlr.press/v202/santurkar23a.html}
}

@article{bisbee2024synthetic,
  author  = {Bisbee, James and Clinton, Joshua D. and Dorff, Cassy and Kenkel, Brenton and Larson, Jennifer M.},
  title   = {Synthetic replacements for human survey data? {The} perils of large language models},
  journal = {Political Analysis},
  volume  = {32},
  number  = {4},
  pages   = {401--416},
  year    = {2024},
  doi     = {10.1017/pan.2024.5}
}

@article{wang2025misportray,
  author  = {Wang, Angelina and Morgenstern, Jamie and Dickerson, John P.},
  title   = {Large language models that replace human participants can harmfully misportray and flatten identity groups},
  journal = {Nature Machine Intelligence},
  volume  = {7},
  number  = {3},
  pages   = {400--411},
  year    = {2025},
  doi     = {10.1038/s42256-025-00986-z}
}

@misc{keskar2019ctrl,
  author        = {Keskar, Nitish Shirish and McCann, Bryan and Varshney, Lav R. and Xiong, Caiming and Socher, Richard},
  title         = {{CTRL}: A conditional transformer language model for controllable generation},
  year          = {2019},
  eprint        = {1909.05858},
  archivePrefix = {arXiv},
  primaryClass  = {cs.CL},
  url           = {https://arxiv.org/abs/1909.05858}
}

@inproceedings{dathathri2020pplm,
  author    = {Dathathri, Sumanth and Madotto, Andrea and Lan, Janice and Hung, Jane and Frank, Eric and Molino, Piero and Yosinski, Jason and Liu, Rosanne},
  title     = {Plug and play language models: A simple approach to controlled text generation},
  booktitle = {International Conference on Learning Representations ({ICLR})},
  year      = {2020},
  url       = {https://openreview.net/forum?id=H1edEyBKDS}
}

@misc{qwen2026qwen35,
  author       = {{Qwen Team}},
  title        = {{Qwen3.5}: Towards native multimodal agents},
  year         = {2026},
  howpublished = {Official release blog and model cards, Alibaba Cloud, \url{https://qwen.ai/blog?id=qwen3.5}},
  note         = {Accessed 10 September 2026}
}

@techreport{castiglione2015primer,
  author      = {Castiglione, Joe and Bradley, Mark and Gliebe, John},
  title       = {Activity-Based Travel Demand Models: A Primer},
  institution = {Transportation Research Board, Strategic Highway Research Program 2},
  number      = {S2-C46-RR-1},
  address     = {Washington, DC},
  year        = {2015},
  url         = {https://doi.org/10.17226/22357}
}

@article{drchal2019scheduler,
  author  = {Drchal, Jan and {\v{C}}ertick{\'y}, Michal and Jakob, Michal},
  title   = {Data-driven activity scheduler for agent-based mobility models},
  journal = {Transportation Research Part C: Emerging Technologies},
  year    = {2019},
  volume  = {98},
  pages   = {370--390},
  doi     = {10.1016/j.trc.2018.12.002}
}

@article{jiang2012clustering,
  author  = {Jiang, Shan and Ferreira, Joseph and Gonz{\'a}lez, Marta C.},
  title   = {Clustering daily patterns of human activities in the city},
  journal = {Data Mining and Knowledge Discovery},
  year    = {2012},
  volume  = {25},
  number  = {3},
  pages   = {478--510},
  doi     = {10.1007/s10618-012-0264-z}
}

@article{schlich2003habitual,
  author  = {Schlich, Robert and Axhausen, Kay W.},
  title   = {Habitual travel behaviour: Evidence from a six-week travel diary},
  journal = {Transportation},
  year    = {2003},
  volume  = {30},
  number  = {1},
  pages   = {13--36},
  doi     = {10.1023/A:1021230507071}
}

@article{hanson1988systematic,
  author  = {Hanson, Susan and Huff, James O.},
  title   = {Systematic variability in repetitious travel},
  journal = {Transportation},
  year    = {1988},
  volume  = {15},
  number  = {1--2},
  pages   = {111--135},
  doi     = {10.1007/BF00167983}
}

@article{pas1988weekly,
  author  = {Pas, Eric I.},
  title   = {Weekly travel-activity behavior},
  journal = {Transportation},
  year    = {1988},
  volume  = {15},
  number  = {1--2},
  pages   = {89--109},
  doi     = {10.1007/BF00167982}
}

@article{susilo2014repetitions,
  author  = {Susilo, Yusak O. and Axhausen, Kay W.},
  title   = {Repetitions in individual daily activity--travel--location patterns: a study using the {Herfindahl}--{Hirschman} Index},
  journal = {Transportation},
  year    = {2014},
  volume  = {41},
  number  = {5},
  pages   = {995--1011},
  doi     = {10.1007/s11116-014-9519-4}
}

@article{axhausen2002rhythms,
  author  = {Axhausen, Kay W. and Zimmermann, Andrea and Sch{\"o}nfelder, Stefan and Rindsf{\"u}ser, Guido and Haupt, Thomas},
  title   = {Observing the rhythms of daily life: A six-week travel diary},
  journal = {Transportation},
  year    = {2002},
  volume  = {29},
  number  = {2},
  pages   = {95--124},
  doi     = {10.1023/A:1014247822322}
}

@inproceedings{wang2024llmob,
  author        = {Wang, Jiawei and Jiang, Renhe and Yang, Chuang and Wu, Zengqing and Onizuka, Makoto and Shibasaki, Ryosuke and Koshizuka, Noboru and Xiao, Chuan},
  title         = {Large Language Models as Urban Residents: An {LLM} Agent Framework for Personal Mobility Generation},
  year          = {2024},
  booktitle     = {Advances in Neural Information Processing Systems 37 ({NeurIPS} 2024)},
  eprint        = {2402.14744},
  archivePrefix = {arXiv},
  primaryClass  = {cs.AI},
  url           = {https://arxiv.org/abs/2402.14744}
}

@misc{wang2023llmmob,
  author        = {Wang, Xinglei and Fang, Meng and Zeng, Zichao and Cheng, Tao},
  title         = {Where Would {I} Go Next? {L}arge Language Models as Human Mobility Predictors},
  year          = {2023},
  eprint        = {2308.15197},
  archivePrefix = {arXiv},
  primaryClass  = {cs.AI},
  url           = {https://arxiv.org/abs/2308.15197}
}

@inproceedings{feng2024agentmove,
  author    = {Feng, Jie and Du, Yuwei and Zhao, Jie and Li, Yong},
  title     = {{AgentMove}: A Large Language Model based Agentic Framework for Zero-shot Next Location Prediction},
  booktitle = {Proceedings of the 2025 Conference of the Nations of the Americas Chapter of the Association for Computational Linguistics: Human Language Technologies (Volume 1: Long Papers)},
  year      = {2025},
  pages     = {1322--1338},
  publisher = {Association for Computational Linguistics},
  doi       = {10.18653/v1/2025.naacl-long.61}
}

@article{haydari2026mobilitygpt,
  author  = {Haydari, Ammar and Chen, Dongjie and Lai, Zhengfeng and Zhang, Michael and Chuah, Chen-Nee},
  title   = {{MobilityGPT}: Enhanced Human Mobility Modeling With a {GPT} Model},
  journal = {IEEE Transactions on Intelligent Transportation Systems},
  year    = {2026},
  volume  = {27},
  number  = {1},
  pages   = {1681--1694},
  doi     = {10.1109/TITS.2025.3626357}
}

@misc{hinton2015distilling,
  author        = {Hinton, Geoffrey and Vinyals, Oriol and Dean, Jeff},
  title         = {Distilling the Knowledge in a Neural Network},
  year          = {2015},
  eprint        = {1503.02531},
  archivePrefix = {arXiv},
  primaryClass  = {stat.ML},
  url           = {https://arxiv.org/abs/1503.02531}
}

@inproceedings{wei2022cot,
  author        = {Wei, Jason and Wang, Xuezhi and Schuurmans, Dale and Bosma, Maarten and Ichter, Brian and Xia, Fei and Chi, Ed and Le, Quoc and Zhou, Denny},
  title         = {Chain-of-Thought Prompting Elicits Reasoning in Large Language Models},
  year          = {2022},
  booktitle     = {Advances in Neural Information Processing Systems 35 ({NeurIPS} 2022)},
  eprint        = {2201.11903},
  archivePrefix = {arXiv},
  primaryClass  = {cs.CL},
  url           = {https://arxiv.org/abs/2201.11903}
}

@inproceedings{ho2023teachers,
  author    = {Ho, Namgyu and Schmid, Laura and Yun, Se-Young},
  title     = {Large Language Models Are Reasoning Teachers},
  booktitle = {Proceedings of the 61st Annual Meeting of the Association for Computational Linguistics (Volume 1: Long Papers)},
  year      = {2023},
  pages     = {14852--14882},
  publisher = {Association for Computational Linguistics},
  doi       = {10.18653/v1/2023.acl-long.830}
}

@inproceedings{magister2023teaching,
  author    = {Magister, Lucie Charlotte and Mallinson, Jonathan and Adamek, Jakub and Malmi, Eric and Severyn, Aliaksei},
  title     = {Teaching Small Language Models to Reason},
  booktitle = {Proceedings of the 61st Annual Meeting of the Association for Computational Linguistics (Volume 2: Short Papers)},
  year      = {2023},
  pages     = {1773--1781},
  publisher = {Association for Computational Linguistics},
  doi       = {10.18653/v1/2023.acl-short.151}
}

@inproceedings{fu2023specializing,
  author        = {Fu, Yao and Peng, Hao and Ou, Litu and Sabharwal, Ashish and Khot, Tushar},
  title         = {Specializing Smaller Language Models towards Multi-Step Reasoning},
  year          = {2023},
  booktitle     = {Proceedings of the 40th International Conference on Machine Learning ({ICML} 2023)},
  series        = {Proceedings of Machine Learning Research},
  volume        = {202},
  publisher     = {PMLR},
  eprint        = {2301.12726},
  archivePrefix = {arXiv},
  primaryClass  = {cs.CL},
  url           = {https://arxiv.org/abs/2301.12726}
}

@misc{mukherjee2023orca,
  author        = {Mukherjee, Subhabrata and Mitra, Arindam and Jawahar, Ganesh and Agarwal, Sahaj and Palangi, Hamid and Awadallah, Ahmed},
  title         = {{Orca}: Progressive Learning from Complex Explanation Traces of {GPT-4}},
  year          = {2023},
  eprint        = {2306.02707},
  archivePrefix = {arXiv},
  primaryClass  = {cs.CL},
  url           = {https://arxiv.org/abs/2306.02707}
}

@inproceedings{zhang2018persona,
  author    = {Zhang, Saizheng and Dinan, Emily and Urbanek, Jack and Szlam, Arthur and Kiela, Douwe and Weston, Jason},
  title     = {Personalizing Dialogue Agents: I have a dog, do you have pets too?},
  booktitle = {Proceedings of the 56th Annual Meeting of the Association for Computational Linguistics (Volume 1: Long Papers)},
  year      = {2018},
  pages     = {2204--2213},
  publisher = {Association for Computational Linguistics},
  doi       = {10.18653/v1/P18-1205}
}

@misc{ge2024personahub,
  author        = {Ge, Tao and Chan, Xin and Wang, Xiaoyang and Yu, Dian and Mi, Haitao and Yu, Dong},
  title         = {Scaling Synthetic Data Creation with 1,000,000,000 Personas},
  year          = {2024},
  eprint        = {2406.20094},
  archivePrefix = {arXiv},
  primaryClass  = {cs.CL},
  url           = {https://arxiv.org/abs/2406.20094}
}

@inproceedings{park2023generative,
  author    = {Park, Joon Sung and O'Brien, Joseph and Cai, Carrie Jun and Morris, Meredith Ringel and Liang, Percy and Bernstein, Michael S.},
  title     = {Generative Agents: Interactive Simulacra of Human Behavior},
  booktitle = {Proceedings of the 36th Annual ACM Symposium on User Interface Software and Technology},
  year      = {2023},
  pages     = {1--22},
  publisher = {ACM},
  doi       = {10.1145/3586183.3606763}
}

@inproceedings{beck2024sociodemographic,
  author    = {Beck, Tilman and Schuff, Hendrik and Lauscher, Anne and Gurevych, Iryna},
  title     = {Sensitivity, Performance, Robustness: Deconstructing the Effect of Sociodemographic Prompting},
  booktitle = {Proceedings of the 18th Conference of the European Chapter of the Association for Computational Linguistics (Volume 1: Long Papers)},
  year      = {2024},
  pages     = {2589--2615},
  publisher = {Association for Computational Linguistics},
  doi       = {10.18653/v1/2024.eacl-long.159}
}

@inproceedings{hu2024persona,
  author    = {Hu, Tiancheng and Collier, Nigel},
  title     = {Quantifying the Persona Effect in {LLM} Simulations},
  booktitle = {Proceedings of the 62nd Annual Meeting of the Association for Computational Linguistics (Volume 1: Long Papers)},
  year      = {2024},
  pages     = {10289--10307},
  publisher = {Association for Computational Linguistics},
  doi       = {10.18653/v1/2024.acl-long.554}
}

@article{pas1987intrapersonal,
  author  = {Pas, Eric I.},
  title   = {Intrapersonal variability and model goodness-of-fit},
  journal = {Transportation Research Part A: General},
  year    = {1987},
  volume  = {21},
  number  = {6},
  pages   = {431--438},
  doi     = {10.1016/0191-2607(87)90032-X}
}

@article{koushik2023schedule,
  author  = {Koushik, Anil and Manoj, M. and Nezamuddin, N. and Prathosh, A. P.},
  title   = {Activity Schedule Modeling Using Machine Learning},
  journal = {Transportation Research Record: Journal of the Transportation Research Board},
  year    = {2023},
  volume  = {2677},
  number  = {8},
  pages   = {1--23},
  doi     = {10.1177/03611981231155426}
}

@article{shone2025synthesising,
  author  = {Shone, Fred and Hillel, Tim},
  title   = {Synthesising activity participations and scheduling with deep generative machine learning},
  journal = {Transportation Research Part C: Emerging Technologies},
  year    = {2025},
  volume  = {179},
  pages   = {105273},
  doi     = {10.1016/j.trc.2025.105273}
}

@misc{shone2025blackbox,
  author        = {Shone, Fred and Hillel, Tim},
  title         = {Black box behavioural modelling: Predicting human activity schedules with a deep conditional generative approach},
  year          = {2025},
  eprint        = {2512.04223},
  archivePrefix = {arXiv},
  primaryClass  = {cs.LG},
  url           = {https://arxiv.org/abs/2512.04223}
}

@article{horl2021synthetic,
  author  = {H{\"o}rl, Sebastian and Bala{\'c}, Milo{\v{s}}},
  title   = {Synthetic population and travel demand for {Paris} and {{\^I}le-de-France} based on open and publicly available data},
  journal = {Transportation Research Part C: Emerging Technologies},
  year    = {2021},
  volume  = {130},
  pages   = {103291},
  doi     = {10.1016/j.trc.2021.103291}
}

@inproceedings{bhandari2024urban,
  author    = {Bhandari, Prabin and Anastasopoulos, Antonios and Pfoser, Dieter},
  title     = {Urban Mobility Assessment Using {LLMs}},
  booktitle = {Proceedings of the 32nd ACM International Conference on Advances in Geographic Information Systems},
  year      = {2024},
  pages     = {67--79},
  publisher = {ACM},
  doi       = {10.1145/3678717.3691221}
}

@inproceedings{zhang2024agentic,
  author    = {Zhang, Yurong and Zhang, Kunyi and Pang, Yanbo and Sekimoto, Yoshihide},
  title     = {Agentic Large Language Models for Generating Large-Scale Urban Daily Activity Patterns},
  booktitle = {2024 IEEE International Conference on Big Data (BigData)},
  year      = {2024},
  pages     = {6815--6822},
  publisher = {IEEE},
  doi       = {10.1109/BigData62323.2024.10825138}
}

@article{liu2026persona,
  author  = {Liu, Tianming and Li, Manzi and Yin, Yafeng},
  title   = {Aligning {LLM} with Humans for Travel Choices: A Persona-Based Embedding Learning Approach},
  journal = {Transportation Science},
  year    = {2026},
  volume  = {60},
  number  = {5},
  pages   = {806--827},
  doi     = {10.1287/trsc.2025.0330}
}

@article{liu2026dual,
  author  = {Liu, Tianming and Yang, Jirong and Yin, Yafeng and Li, Manzi and Wang, Linghao and Zhu, Zheng},
  title   = {Aligning {LLM} agents with human learning and adjustment behavior: A dual agent approach},
  journal = {Transportation Research Part C: Emerging Technologies},
  year    = {2026},
  volume  = {191},
  pages   = {105818},
  doi     = {10.1016/j.trc.2026.105818}
}

@misc{qin2026semapop,
  author        = {Qin, Zhenlin and Ling, Yancheng and Wang, Leizhen and Pereira, Francisco C{\^a}mara and Ma, Zhenliang},
  title         = {{SemaPop}: Semantic-Persona Conditioned and Controllable Population Synthesis},
  year          = {2026},
  eprint        = {2602.11569},
  archivePrefix = {arXiv},
  primaryClass  = {cs.AI},
  url           = {https://arxiv.org/abs/2602.11569}
}

@article{vapnik2009lupi,
  author  = {Vapnik, Vladimir and Vashist, Akshay},
  title   = {A new learning paradigm: Learning using privileged information},
  journal = {Neural Networks},
  year    = {2009},
  volume  = {22},
  number  = {5--6},
  pages   = {544--557},
  doi     = {10.1016/j.neunet.2009.06.042}
}

@inproceedings{lopezpaz2016unifying,
  author        = {Lopez-Paz, David and Bottou, L{\'e}on and Sch{\"o}lkopf, Bernhard and Vapnik, Vladimir},
  title         = {Unifying distillation and privileged information},
  year          = {2016},
  booktitle     = {International Conference on Learning Representations ({ICLR} 2016)},
  eprint        = {1511.03643},
  archivePrefix = {arXiv},
  primaryClass  = {stat.ML},
  url           = {https://arxiv.org/abs/1511.03643}
}

@misc{snell2022context,
  author        = {Snell, Charlie and Klein, Dan and Zhong, Ruiqi},
  title         = {Learning by Distilling Context},
  year          = {2022},
  eprint        = {2209.15189},
  archivePrefix = {arXiv},
  primaryClass  = {cs.CL},
  url           = {https://arxiv.org/abs/2209.15189}
}

@inproceedings{koh2020concept,
  author        = {Koh, Pang Wei and Nguyen, Thao and Tang, Yew Siang and Mussmann, Stephen and Pierson, Emma and Kim, Been and Liang, Percy},
  title         = {Concept Bottleneck Models},
  year          = {2020},
  booktitle     = {Proceedings of the 37th International Conference on Machine Learning ({ICML} 2020)},
  series        = {Proceedings of Machine Learning Research},
  volume        = {119},
  publisher     = {PMLR},
  eprint        = {2007.04612},
  archivePrefix = {arXiv},
  primaryClass  = {cs.LG},
  url           = {https://arxiv.org/abs/2007.04612}
}

@inproceedings{moon2024virtual,
  title={Virtual personas for language models via an anthology of backstories},
  author={Moon, Suhong and Abdulhai, Marwa and Kang, Minwoo and Suh, Joseph and Soedarmadji, Widyadewi and Behar, Eran Kohen and Chan, David M},
  booktitle={Proceedings of the 2024 conference on empirical methods in natural language processing},
  pages={19864--19897},
  year={2024}
}

@inproceedings{bhagavatula2020abductive,
  author        = {Bhagavatula, Chandra and {Le Bras}, Ronan and Malaviya, Chaitanya and Sakaguchi, Keisuke and Holtzman, Ari and Rashkin, Hannah and Downey, Doug and Yih, Scott Wen-tau and Choi, Yejin},
  title         = {Abductive Commonsense Reasoning},
  year          = {2020},
  booktitle     = {International Conference on Learning Representations ({ICLR} 2020)},
  eprint        = {1908.05739},
  archivePrefix = {arXiv},
  primaryClass  = {cs.CL},
  url           = {https://arxiv.org/abs/1908.05739}
}

@article{caldarola2022teleworkers,
  author  = {Caldarola, Bernardo and Sorrell, Steve},
  title   = {Do teleworkers travel less? {E}vidence from the {English} {National Travel Survey}},
  journal = {Transportation Research Part A: Policy and Practice},
  year    = {2022},
  volume  = {159},
  pages   = {282--303},
  doi     = {10.1016/j.tra.2022.03.026}
}

@misc{shao2024cpb,
  author        = {Shao, Chenyang and Xu, Fengli and Fan, Bingbing and Ding, Jingtao and Yuan, Yuan and Wang, Meng and Li, Yong},
  title         = {Chain-of-Planned-Behaviour Workflow Elicits Few-Shot Mobility Generation in {LLMs}},
  year          = {2024},
  eprint        = {2402.09836},
  archivePrefix = {arXiv},
  primaryClass  = {cs.AI},
  url           = {https://arxiv.org/abs/2402.09836}
}

@article{benakiva2002hybrid,
  author  = {Ben-Akiva, Moshe and McFadden, Daniel and Train, Kenneth and Walker, Joan and Bhat, Chandra and Bierlaire, Michel and Bolduc, Denis and B{\"o}rsch-Supan, Axel and Brownstone, David and Bunch, David S. and Daly, Andrew and de Palma, Andr{\'e} and Gopinath, Dinesh and Karlstrom, Anders and Munizaga, Marcela A.},
  title   = {Hybrid choice models: {Progress} and challenges},
  journal = {Marketing Letters},
  volume  = {13},
  number  = {3},
  pages   = {163--175},
  year    = {2002},
  doi     = {10.1023/A:1020254301302}
}

@article{muller2014calibration,
  author  = {M{\"u}ller, Kirill and Axhausen, Kay W.},
  title   = {Using survey calibration and statistical matching to reweight and distribute activity schedules},
  journal = {Transportation Research Record: Journal of the Transportation Research Board},
  year    = {2014},
  volume  = {2429},
  number  = {1},
  pages   = {157--167},
  doi     = {10.3141/2429-17}
}

\end{document}